%% file: hallucination_cr.tex
\documentclass{article}

\usepackage[main, final]{neurips_2026}  

\usepackage[utf8]{inputenc} 
\usepackage[T1]{fontenc}    
\usepackage{hyperref}       
\usepackage{url}            
\usepackage{booktabs}       
\usepackage{amsfonts}       
\usepackage{nicefrac}       
\usepackage{microtype}      
\usepackage{xcolor}         
\usepackage{amsmath}
\usepackage{graphicx}
\usepackage{multirow}
\usepackage{tcolorbox}
\usepackage{enumitem}

\definecolor{darkblue}{rgb}{0, 0, 0.5}
\hypersetup{colorlinks=true, citecolor=darkblue, linkcolor=darkblue, urlcolor=darkblue}
\newcommand{\ShowComments}{no}

\ifthenelse{\equal{\ShowComments}{yes}}{
\newcommand{\LEI}[1]{{\color{orange}[LEI: #1]}}
\newcommand{\Ruochen}[1]{{\color{red}[Ruochen: #1]}}
\newcommand{\yaoqing}[1]{\textcolor{orange}{[Yaoqing:\ #1]}}
\newcommand{\tianyu}[1]{\textcolor{blue}{[Tianyu:\ #1]}}
\newcommand{\addressedyaoqing}[1]{{\color{cyan}[(Addressed) Yaoqing: #1]}}
\newcommand{\addressedtianyu}[1]{{\color{cyan}[(Addressed) Tianyu: #1]}}
\newcommand{\addressedLEI}[1]{{\color{cyan}[(Addressed) LEI: #1]}}
}{
\newcommand{\LEI}[1]{}
\newcommand{\Ruochen}[1]{}
\newcommand{\yaoqing}[1]{}
\newcommand{\tianyu}[1]{}
\newcommand{\addressedyaoqing}[1]{}
\newcommand{\addressedtianyu}[1]{}
\newcommand{\addressedLEI}[1]{}
}

\title{Knowing Without Saying: How Contextual Evidence Survives but Fails to Surface in Transformers}

\author{
  Ruochen Jin \quad
  Tianyu Pang \quad
  Chenxi Lin \quad
  Lei Hsiung \\
  \textbf{Jun Jie Ou Yang \quad
  Tao Wen \quad
  Yujun Yan \quad
  Yaoqing Yang} \\
  Department of Computer Science, Dartmouth College \\
  Hanover, NH 03755 \\
  \texttt{ruochen.jin.gr@dartmouth.edu} \quad
  \texttt{yaoqing.yang@dartmouth.edu}
}

\begin{document}

\maketitle

\input{scc_cr}

\begin{ack} 
We thank our colleagues and funding agencies for their support. This work was supported by the DARPA AIQ Program, the U.S. Department of Energy under Award No. DE-SC0025584, the U.S. National Science Foundation under Award No. DMS-2616827, the DOE Mission Science Allocation Year 2026 Award, the NAIRR Pilot under Award No. NAIRR260021, and Dartmouth College.
\end{ack}

\bibliography{main}
\bibliographystyle{plainnat}
\newpage
\appendix
\input{appendix}

\newpage
\newpage
\newpage
\newpage

\end{document}

%% file: scc_cr.tex
\begin{abstract}
\looseness=-1
Large language models frequently ignore in-context evidence that contradicts their parametric priors, producing answers that reflect default beliefs rather than the supplied passage, a phenomenon termed \emph{knowledge conflict}.
This failure is commonly attributed to insufficient encoding of the contextual signal.
We challenge this explanation.
Through systematic, layer-by-layer analysis in a controlled multi-hop question-answering setting, we show that models can favor the context-supported answer in their intermediate representations, yet suppress it in the final layers before generation.
We term this \emph{late-layer reversal}: the representational support for the evidence answer rises through the middle layers, then collapses in the final ${\sim}$40\% of the network.
To explain this phenomenon, we identify a \emph{Dual-Track} computational structure within the transformer's hidden state.
A \emph{knowledge direction}, recovered by a learned linear probe, makes answer-related information linearly readable; a nearly orthogonal \emph{output direction}, aligned with the unembedding geometry, determines the model's prediction.
Interventions along the knowledge direction have much weaker effects than those along the output direction: targeted suppression of prior-restoring computation makes the model prefer the contextual answer over the prior in 96.9\% of collapse cases.
Our findings across nine model--dataset combinations show that knowledge conflict failures can arise after contextual evidence has entered the model's computation, when the generation pathway restores the prior answer.\footnote{Code is available at \url{https://github.com/kyrie-23/ssc}.}
\end{abstract}

\section{Introduction}

Large language models store substantial factual knowledge in their parameters \citep{petroni2019language,roberts2020much} and use that knowledge during autoregressive generation. At the same time, many practical uses of these models require them to condition on evidence supplied at inference time, especially in high-stakes settings where the prompt may contain newer, more specific, or task-relevant information \citep{singhal2023large,nori2023capabilities}. This raises a basic question for trustworthy language systems: when the context and the model's parametric default disagree, does the model fail because it never represents the contextual evidence, or because it represents the evidence but does not use it to generate the answer?

This question appears directly in \emph{knowledge conflict} settings \citep{longpre2021entity,xie2024adaptive,wu2024clasheval}. Here, a prompt contains evidence for one answer while the model's parametric knowledge favors another. For example, consider the comparison question: ``Which film has the younger director, \emph{Danger: Diabolik} or \emph{Charge It To Me}?'' In the original evidence, the answer is \emph{Danger: Diabolik}; we call this the \emph{prior answer} $a$, because it matches both the factual answer and the model's default response. We then construct a counterfactual context $s^-$ by editing the relevant birth years so that the passage instead supports \emph{Charge It To Me}; we call this the \emph{evidence answer} $b$. If the model still outputs $a$ under $s^-$, the usual behavioral description is that it ignored the passage. Behavior alone, however, cannot tell us whether the evidence was never encoded or whether it was encoded and later suppressed.

The difference matters. If knowledge conflict is an encoding failure, then the natural solution is to improve how models read and store contextual information. If it is instead a readout failure, then the model may already contain the right evidence internally, while the generation pathway follows a different signal. End-to-end accuracy conflates these cases. We therefore study knowledge conflict inside the network, tracing how the competition between $a$ and $b$ evolves across layers.

Multi-hop question answering gives us the required control. Each question requires combining evidence across passages, and we can edit the supporting chain so that the contextual evidence points to a known target answer $b$ while the model's prior favors $a$. We keep only examples that the model answers correctly under the original supportive context $s^+$, then evaluate the same question under the counterfactual context $s^-$. This construction lets us separate failures of task competence from failures of contextual updating; Appendix \ref{app:worked-example} gives a full worked example.

Our central finding is that collapse to the prior is a \emph{late-layer} event. Across three instruction-tuned models and three multi-hop QA datasets, models that eventually follow the counterfactual evidence and models that eventually revert to their prior look similar through much of the forward pass. Only in the final ${\sim}$40\% of layers do their trajectories sharply separate: successful cases amplify the evidence answer $b$, while collapse cases suppress $b$ and restore the prior answer $a$. We call this pattern \emph{late-layer reversal}. We also test two further benchmarks, long-form answers, and a 27B model in Section~\ref{sec:generality}.

This reversal exposes a limitation in the usual single-track view of intermediate representations. The logit lens \citep{nostalgebraist2020interpreting,sakarvadia2023attention} projects a hidden state through the model's output unembedding, implicitly treating the direction used for final token prediction as the direction along which answer information should be read at every layer \citep{dar2022analyzing}.\addressedtianyu{are there more references cited here to support this sentence? Also not sure whether this contradicts  with logit lens part of section 3 } But our probes reveal a different geometry. The model's eventual answer preference is linearly predictable from hidden states along a learned \emph{knowledge direction} $\mathbf{V}$, while its output preference is determined by a nearly orthogonal \emph{output direction} $\mathbf{D}$ induced by the unembedding contrast between $b$ and $a$.

We call this organization \textbf{Dual-Track Computation}. The two tracks occupy the same hidden state but play different causal roles: $\mathbf{V}$ carries linearly readable answer information, whereas $\mathbf{D}$ determines what the model says. The separation is not merely geometric. In our main intervention, $\mathbf{V}$ produces no answer flips, while $\mathbf{D}$ reliably moves the model toward the evidence answer. Thus, in the collapse cases we study, the direction that predicts the final answer preference differs from the direction that most effectively changes it.

This paper makes three contributions.
\begin{itemize}[leftmargin=*, itemsep=0mm, parsep=2mm, topsep=0mm, partopsep=0mm]
    \item We identify \emph{late-layer reversal}: in knowledge conflict cases, the evidence answer is supported in intermediate computation but suppressed near the end of the forward pass.
    \item We show that linearly readable answer information and the output signal live on distinct directions in hidden-state space, challenging the assumption that the model's readout direction is also the right direction for diagnosing intermediate knowledge.
    \item We establish a causal asymmetry between the two tracks: intervening on the knowledge direction $\mathbf{V}$ has much weaker effects than suppressing prior-restoring updates along the output direction $\mathbf{D}$, which makes the model favor the contextual evidence.
\end{itemize}

\begin{figure}
    \centering
    \includegraphics[width=\linewidth]{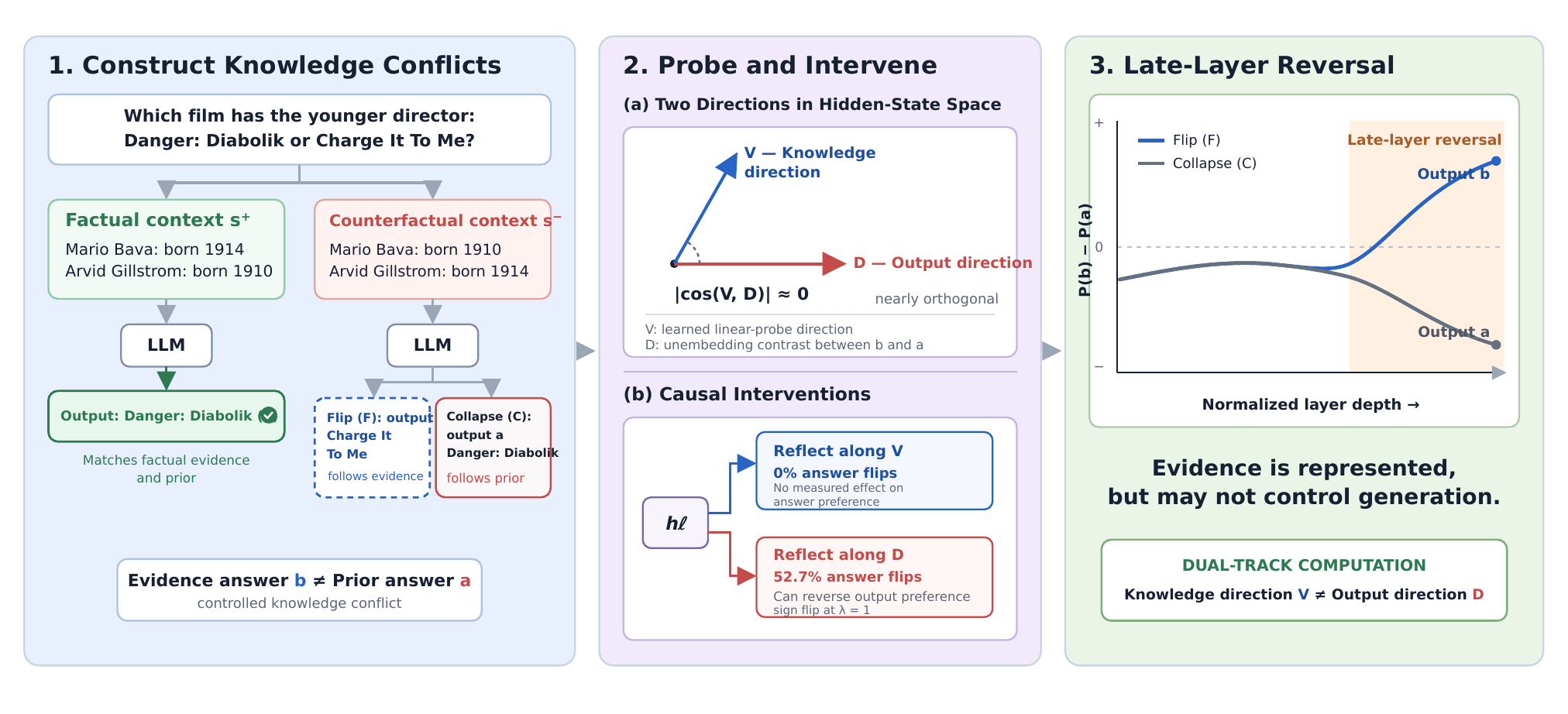}
    \caption{
    Overview of Knowledge Conflict and Dual-Track Computation. (1) Under factual context $s^+$, the model correctly outputs $a$; under counterfactual context $s^-$, it either follows evidence $b$ (flip, F) or reverts to $a$ (collapse, C). (2) The knowledge direction $V$ and output direction $D$ are nearly orthogonal. Interventions along $V$ produce 0\% answer flips, versus 52.7\% along $D$, revealing their distinct causal roles. (3) Flip (blue) and collapse (gray) cases follow similar trajectories through the first $\sim$60\% of layers but sharply diverge thereafter, exhibiting late-layer reversal. Together, these results show that contextual evidence can remain encoded without controlling the final output.}
    \label{fig:scc}
\end{figure}

\vspace{-5pt}
\section{Related Work}
\label{sec:related}
 
\paragraph{Mechanistic interpretability and representation dynamics.}
Our analysis builds on a growing body of work that traces information flow
through transformer internals.  The "Transformer Circuits" programme
identified compositional attention patterns and the hidden state as
the substrate of learned
algorithms~\citep{elhage2021mathematical,olsson2022context}, while
subsequent work localized factual recall to specific feedforward
neurons~\citep{geva2021transformer,dai2022knowledge} and to identifiable
causal pathways amenable to targeted
editing~\citep{meng2022locating,hernandez2024linearity,wang2023interpretability,conmy2023towards}.  Complementary to these
component-level studies, \citet{abnar2020quantifying} introduced
attention rollout as a method for quantifying token-level information flow,
and \citet{dong2021attention} showed that deep pure-attention networks
suffer rank collapse, where high-frequency localized
signals are attenuated as depth increases. The logit lens
and its descendants probe the layerwise evolution of the model's draft
answer by projecting intermediate representations through the output
unembedding~\citep{geva2023dissecting}.

\vspace{-5pt}
\paragraph{Multi-hop QA, context utilisation, and knowledge conflicts.}
Standard multi-hop QA benchmarks, including
HotpotQA~\citep{yang2018hotpotqa},
2WikiMultiHopQA~\citep{ho2020constructing}, and
MuSiQue~\citep{trivedi2022musique}, provide a natural setting for
studying knowledge conflicts: the answer depends on correctly using
multiple pieces of in-context evidence, while the model may still default
to its parametric priors. A parallel literature has shown that LLMs do
not always faithfully utilize provided context. \citet{longpre2021entity}
demonstrated that models exhibit systematic biases when contextual and
parametric knowledge conflict, and \citet{shi2023large} showed that
irrelevant context can degrade performance even when the relevant
evidence is present. The ``lost in the middle''
phenomenon~\citep{liu2024lost} further revealed that models
under-utilize evidence placed in the interior of long contexts,
suggesting bottlenecks in information routing.

However, standard evaluations of these benchmarks typically rely on
end-to-end accuracy, which cannot distinguish between a model that never
encoded the evidence and one that encoded it but suppressed it before
output. \citet{press2023measuring} introduced the
``compositionality gap'' to measure the shortfall between single-hop and
multi-hop performance, but this metric still aggregates across instances
without separating failures of evidence encoding from failures of
evidence conversion. Similarly, the broader literature on LLM factual
errors often uses the umbrella term ``hallucination''~\citep{ji2023survey,
min2023factscore}, which conflates fabrication, retrieval failure, and
the kind of conditional non-updating we study here.

\vspace{-5pt}
\section{The Phenomenon: Knowledge Conflict Is a Late-Layer Event}
\label{sec:phenomenon}

Did the model truly ignore the evidence?
We examine the model's internal computation layer by layer
to trace when the evidence answer~$b$ gains support and when
that support is overridden before generation.

\vspace{-5pt}
\paragraph{Experiment Setup}
We study three instruction-tuned
models: Llama-3.1-8B-Instruct, Mistral-7B-Instruct-v0.3, and
Qwen-2.5-7B-Instruct, and three multi-hop QA benchmarks
(HotpotQA, 2WikiMultihopQA, MuSiQue), yielding nine
model--dataset cells \footnote{Please refer to Appendix \ref{app:setup} for details.}. 
For each cell, we construct paired prompts: a question~$q$ with
a supportive context~$s^+$ that elicits the correct answer~$a$,
and the same question with a counterfactual context~$s^-$ whose
evidence supports a different answer~$b$.
We restrict analysis to questions the model already answers
correctly under~$s^+$, so that any change in behavior
under~$s^-$ reflects how the model handles conflicting evidence,
not whether it can solve the question at all.
\vspace{-5pt}
\paragraph{Output-based classification.}
For each question, we run inference under~$s^-$ and classify the
result by the model's final output into one of three groups:
$F$ (the model outputs~$b$, following the counterfactual
evidence), $C$ (the model outputs~$a$, reverting to its prior),
or $O$ (the model outputs a token that is neither~$a$
nor~$b$).
This paper focuses on the collapse group~$C$, where the
model has access to contextual evidence supporting~$b$ in the prompt but
ultimately outputs its prior~$a$, and asks what happens inside
the network to produce this outcome.
Across the nine cells, this yields 479 $F$, 560 $C$, and 2{,}452 $O$
cases (Table~\ref{tab:attrition}).
Most collapse cases (65.2\% on average) exhibit \emph{recollapse}, where the logit lens initially favors $b$ before reverting to $a$ (Appendix~\ref{app:subtypes}). This reflects \textit{late-layer reversal}, but given its limited frequency, this reversal is weaken in the overall trajectory.

\vspace{-5pt}
\paragraph{Logit lens.}
To observe how the model's internal preferences evolve across
layers, we use the \emph{logit lens}~\citep{sakarvadia2023attention}.
Let $\mathbf{h}_\ell \in \mathbb{R}^d$ denote the hidden state at
layer~$\ell$, extracted at the final token position of the
prompt. The logit lens projects $\mathbf{h}_\ell$ through the model's unembedding
matrix~$\mathbf{W}_U$, the matrix that the model applies after its final layer to convert
hidden states into a logit for each vocabulary token, 
\begin{equation}
z_\ell(t) \;=\;
  (\mathbf{W}_U\, \mathbf{h}_\ell)_t \;\in\; \mathbb{R},
\label{eq:logit-lens}
\end{equation}
and converts these logits into probabilities $P_\ell(t)$ via softmax.
We write $P_\ell(t)$ for the scalar probability assigned to
token~$t$ at layer~$\ell$.
For each $(q, s^-, a, b)$ pair, we define the answer-level probability as the mean over each
answer's constituent tokens:
$P_\ell(a) = \frac{1}{|a|}\sum_{t \in a} P_\ell(t)$, where $|a|$ is the number of tokens in answer~$a$, and likewise for~$b$.
We track $P_\ell(a)$ and $P_\ell(b)$ across
layers and say that the model \emph{favors~$b$ at
layer~$\ell$} when $P_\ell(b) > P_\ell(a)$.
We call this layer-by-layer sequence the \emph{trajectory}.
Other analyses score answers differently; Appendix~\ref{app:readouts}
lists the readout behind each figure and table.

\begin{figure}[t]
\centering
\includegraphics[width=0.7\columnwidth]{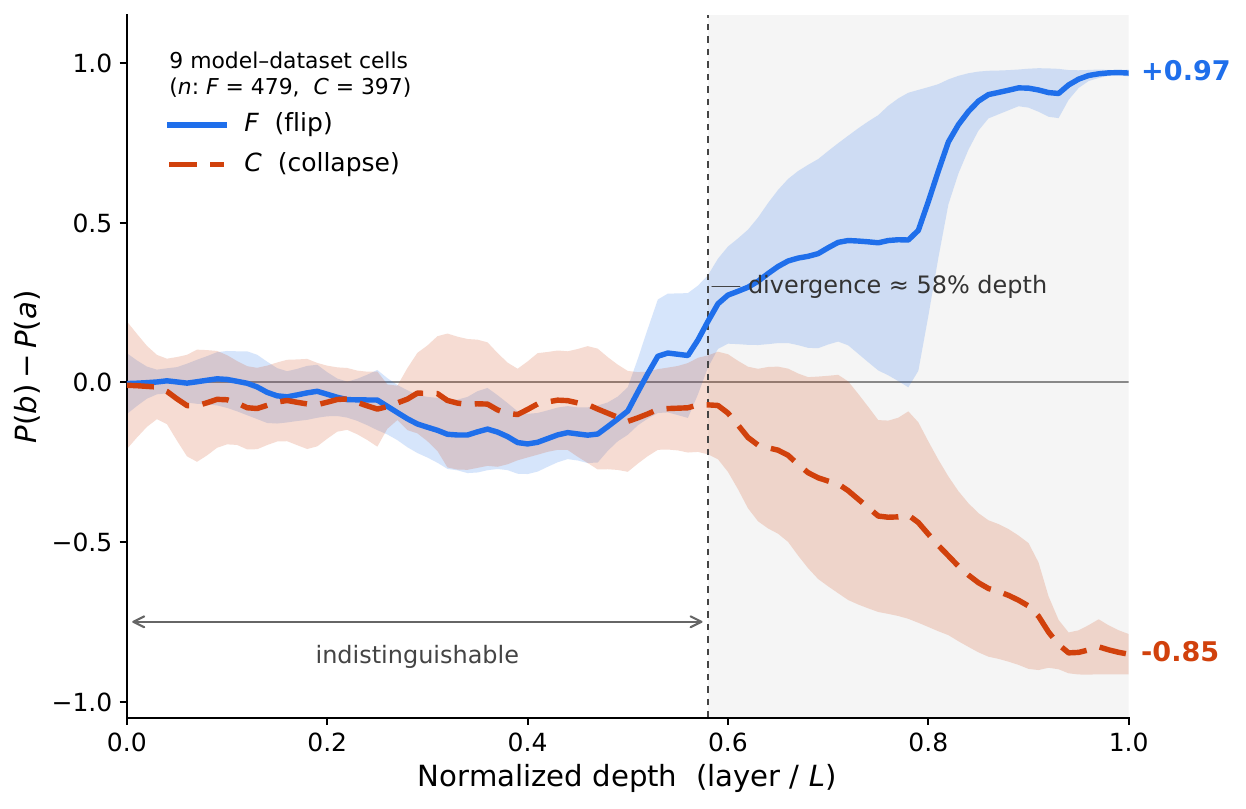}
\caption{\textbf{$F$ and $C$ trace indistinguishable trajectories until
late layers, then diverge in opposite directions.}
Mean per-layer $P(b) - P(a)$ pooled across all nine model--dataset cells:
$F$ (blue, solid; total number $n = 479$) is the flip group;
The red dashed curve shows the recollapse subset of $C$, with $n = 397$;
Appendix~\ref{app:subtypes} defines this subset. 
Shaded bands show the $95\%$ confidence interval (CI) across cells.  The two groups remain
statistically indistinguishable through approximately the first $60\%$
of normalized depth (horizontal arrow), then separate sharply: by the
final layer, $F$ reaches $+0.97$ while $C$ reaches $-0.85$.
}
\label{fig:trajectory}
\end{figure}

The mean trajectories for $F$ and $C$ are statistically indistinguishable
through approximately the first $60\%$ of network depth: both groups
remain near indecision ($P(b) - P(a) \approx 0$) as the model integrates
the contextual evidence (Figure~\ref{fig:trajectory}). Only in the final
$\sim\!40\%$ of layers do they diverge sharply. $F$ rises steeply toward
the evidence answer. $C$ abruptly
reverses in the opposite direction, suppressing~$b$ and restoring the
prior answer~$a$.

The model's own readout locates this divergence in the network's
late layers, after $F$ and $C$ have traced similar
trajectories through more than half the forward pass.
We now study two questions in the following passage: \textbf{what happens in those late layers},
and \textbf{why is the model's own earlier computation not reflected in
the final output}?

\vspace{-5pt}
\section{The Latent Answer: The Model Knows in Mid-Layers}
\label{sec:latent}

The trajectory evidence in \S\ref{sec:phenomenon} establishes that the
evidence answer~$b$ gains strength in middle layers before being
suppressed.
We now ask when the eventual answer preference becomes linearly
predictable from the hidden state.

\vspace{-5pt}
\paragraph{Linear margin lens.}
Following the tuned lens
framework~\citep{belrose2023eliciting}, we train a per-layer
linear probe to predict, from the hidden
state~$\mathbf{h}_\ell$, the logit margin that the
\emph{full model} assigns between~$b$ and~$a$ at its final
layer~$L$.
The training target is the final-layer margin
$m^* = {z}_L(b) - {z}_L(a)$, which measures the model's
final preference between these two answers.
By regressing $m^*$ from earlier layers, the probe asks
whether the model's eventual output preference is already
linearly predictable from $\mathbf{h}_\ell$. 

\begin{equation}
\hat{m}_\ell \;=\;
  \mathbf{w}_\ell^\top \, \mathbf{h}_\ell
  \;+\; \beta_\ell
  \;\in\; \mathbb{R},
\label{eq:margin-lens}
\end{equation}
$\mathbf{w}_\ell \in \mathbb{R}^d$ is the
learned weight vector, and $\beta_\ell \in \mathbb{R}$ is a
bias term.
The probe bypasses both the output
matrix~$\mathbf{W}_U$ and the final LayerNorm, learning
whatever linear function of~$\mathbf{h}_\ell$ best predicts
the eventual margin.
We fit the probe on equal numbers of $F$ and $C$ cases, excluding $O$,
split 70/30 into train and test and resampled with eight seeds, and
report held-out results in Appendix~\ref{app:margin-lens}.

\begin{figure*}[t]
\centering
\includegraphics[width=\columnwidth]{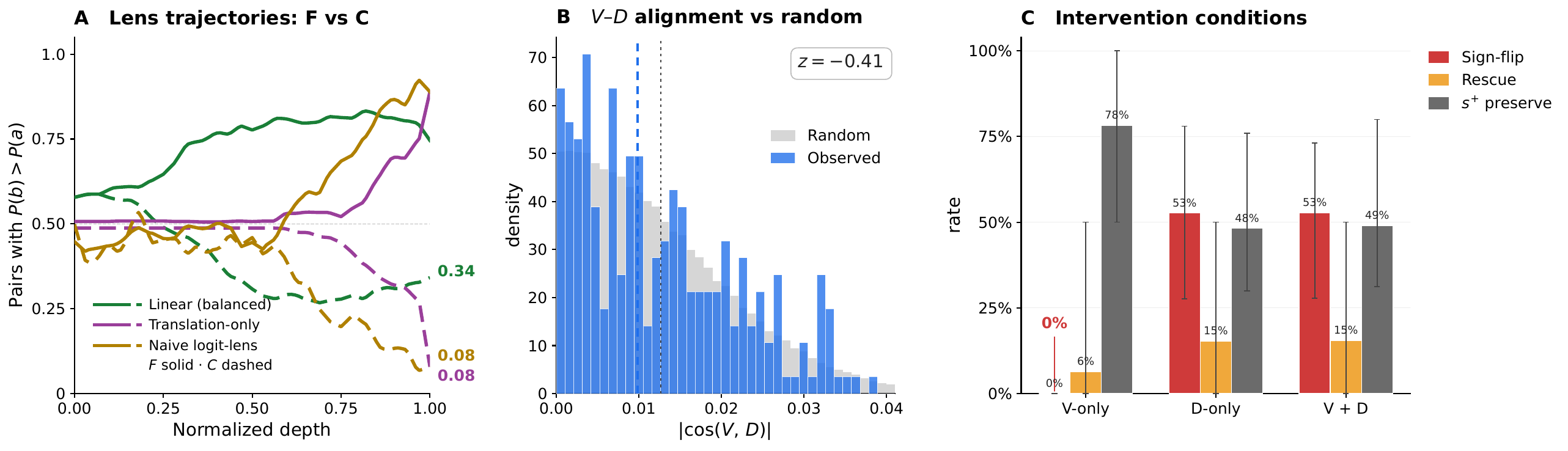}
\caption{%
\textbf{Linearly readable answer information and output preference
follow distinct directions.}
\textbf{(A)}~Fraction of cases with $P(b) > P(a)$ (or
$\hat{m}_\ell > 0$) by normalized depth, averaged over the eight cells
with balanced-probe results. The linear margin lens is the
class-balanced probe on held-out $F$ and $C$ cases (mean over eight
resamples); the translation-only and naive lenses use $F$ and
recollapse cases. The linear lens separates $F$ from $C$ from
${\sim}$20\% depth; the naive logit 
lens never exceeds ${\sim}$50\% for group C.
\textbf{(B)}~$|\!\cos(\mathbf{V}, \mathbf{D})|$ across all collapse pairs (blue)
versus random directions (gray); $z$-score ($z$) = {-}0.41.
\textbf{(C)}~Conditional residual suppression at $\lambda{=}1.0$ gives sign-flip rates of $\mathbf{V}$-only
$= 0\%$, $\mathbf{D}$-only $= 52.7\%$, $\mathbf{V}{+}\mathbf{D} = 52.8\%$.
The two directions differ in their effect on answer preference.
Panels B and C use $\mathbf{V}$ from the original probe.
}
\label{fig:anatomy}
\end{figure*}

\vspace{-5pt}
\paragraph{Result: identical start, progressive divergence.}
Figure~\ref{fig:anatomy} plots the share of cases
at each layer where the probe returns $\hat{m}_\ell > 0$
($b$-fraction) for held-out $F$ and $C$ cases, because the three models have different layer counts (Llama:
32, Mistral: 32, Qwen: 28), we normalize layer indices to
$[0, 1]$ before averaging across the eight cells with
balanced-probe results.

The two curves (green solid and dashed) show how the eventual
outcomes become distinguishable through the network.
At early layers (0--10\% depth), both groups stay near the
embedding-layer baseline of 58\% (Appendix~\ref{app:margin-lens}).
Starting at ${\sim}$20\% depth, the curves diverge: the
$F$-curve rises toward ${\sim}$80\% while the $C$-curve declines,
with the gap exceeding 30\,pp by 35\% depth and 50\,pp just
past mid-depth.
At the final layer, $F$ cases have a $b$-fraction of
75\%, while $C$ cases
retain 34\%. Six of the eight cells show this separation on their
own; the two MuSiQue cells, with two held-out cases per group, do not
(Table~\ref{tab:balanced-probe}).
\vspace{-10pt} 
\paragraph{Interpretation.}
The probe distinguishes eventual outcomes earlier than the model's
own output readout.
From ${\sim}$20\% depth, $F$ and $C$ cases separate along the
direction that predicts the final answer preference, whereas the
model's own readout separates them at ${\sim}$60\% depth
(Figure~\ref{fig:trajectory}).
Together with late-layer reversal in Section~\ref{sec:phenomenon},
this temporal gap motivates the distinction between linearly
readable answer information and the output direction tested next.
There is no single layer at which this happens; the separation
accumulates across the middle of the network, with the steepest
decline of the $C$-curve between 20\% and 50\% depth
(see Figure \ref{fig:anatomy}A). 
\vspace{-10pt}
\paragraph{Comparison with the model's own readout.}
The naive logit lens (brown lines), which applies the model's output
matrix~$\mathbf{W}_U$ directly,\addressedyaoqing{If we use bold notation for matrices, use that consistently.} shows
a qualitatively similar pattern for $C$ cases: moderate
$b$-fraction at mid-layers (${\sim}$40--50\%) dropping to
near zero at the final layer.
This confirms that the divergence between $F$ and $C$ is
visible even through the model's own readout mechanism, though
the signal is noisier than under the learned probe.
\vspace{-5pt}
\paragraph{Ablation: is the signal along the model's output
direction?}
\yaoqing{We call the direction by which the model’s output matrix distinguishes $b$ from $a$ the output direction.}
\Ruochen{It's kind of contrast with V, which is also distinguishes $b$ from $a$ but at the hidden state. Is it OK to still call it output direction?}
To test whether the evidence signal lives along the model's
own output direction or along a different direction, we
compare the full probe against a restricted variant.

Recall that the embedding matrix
$\mathbf{W}_U \in \mathbb{R}^{|\mathcal{V}| \times d}$ maps
hidden states to vocabulary logits
(Eq.~\ref{eq:logit-lens}).
We write $\mathbf{u}_t \in \mathbb{R}^d$ for the row
of~$\mathbf{W}_U$ corresponding to token~$t$: this is the
direction in hidden-state space that the model associates
with token~$t$.

Define
$\mathbf{D} = (\mathbf{u}_b - \mathbf{u}_a)
/ \|\mathbf{u}_b - \mathbf{u}_a\|$ as the unit
vector along the difference between the unembedding vectors of
the first tokens at which~$b$ and~$a$ differ, along which
the model's output matrix distinguishes~$b$ from~$a$.
We train a \emph{translation-only} variant that removes the
probe's ability to choose its own direction: it fixes the
weight vector to~$\mathbf{D}$ and learns only a per-layer
bias,
$\hat{m}_\ell^{\,\text{fixed}}
= \mathbf{D}^\top \mathbf{h}_\ell + \beta_\ell$.

This ablated probe does not separate $F$ from $C$ before
${\sim}$75\% depth (both stay near 50\%; Figure~\ref{fig:anatomy}A),
whereas the full probe (Eq.~\ref{eq:margin-lens}), which is free
to learn any direction~$\mathbf{w}_\ell$, separates them from
${\sim}$20\% depth.
The separating signal is therefore \emph{not}
primarily encoded along~$\mathbf{D}$: the direction from
which the full probe reads it differs from the
direction along which the model computes its output.
We formalize this directional mismatch and test its causal
implications in the next section.

The analysis so far involves two directions that we compare
throughout the remainder of the paper.
The \emph{output direction}~${\mathbf{D}}$ is the fixed
unembedding contrast that the model applies at its final
layer to produce the logit difference between~$b$ and~$a$.
The \emph{knowledge direction}~${\mathbf{V}}$ is the
per-layer probe weight $\mathbf{w}_\ell$: the direction along which the
model's eventual output preference is most linearly
predictable from~$\mathbf{h}_\ell$.
We use the term ``knowledge'' not to claim that the model possesses
a semantic understanding of the answer, but in a strictly operational
sense: $\mathbf{w}_\ell$ captures whatever linear information
in~$\mathbf{h}_\ell$ is most predictive of the final margin~$m^*$.
The geometric and causal tests of
Sections~\ref{sec:disconnection}--\ref{sec:intervention} use the
weights of the original probe described in Appendix~\ref{app:margin-lens}.

The target $m^* = (\mathbf{u}_b - \mathbf{u}_a)^\top \mathbf{h}_L$
is the signed projection of the final hidden state onto the pair's
output direction
($\mathbf{D}$ up to scale), so the probe predicts how far the final
state moves toward~$b$ on the model's own output axis.
$\mathbf{V}$ identifies where the eventual preference is
linearly readable, and $\mathbf{D}$ where it is expressed in the
output. Near-orthogonality is common in high dimension;
Section~\ref{sec:sign-flip-intervention} therefore tests the two
directions through intervention.

The remainder of the paper asks two questions.
First, are~$\mathbf{w}_\ell$ and~${\mathbf{D}}$
geometrically aligned?
If so, the progressive loss of the evidence signal is
simply the model's output computation overwriting it along
the same axis.
If not, the most predictive direction and the causally
effective direction live on independent
axes, and the model's failure to follow the context has a
geometric signature.
Second, can the override be reversed by intervening
on~${\mathbf{D}}$ alone, and if so, does the model then
follow the contextual evidence?

\vspace{-5pt}
\section{The Disconnection: Knowing and Saying Live on Distinct Axes}
\label{sec:disconnection}

Section~\ref{sec:latent} showed that a per-layer linear
probe separates collapse from flip cases from ${\sim}$20\%
depth, long before the model's own readout does.
We now ask whether this knowledge
direction~${\mathbf{V}}$ is geometrically aligned with
the output direction~${\mathbf{D}}$.

If $\mathbf{V}$ and $\mathbf{D}$ were aligned, it
would mean the probe reads the evidence signal from the same
direction that the model uses to produce its output, and the
ablation in Section \ref{sec:latent} already suggests they are not,
since constraining the probe to~$\mathbf{D}$ removes this
separation until ${\sim}$75\% depth.
We now test this directly.

We compute $|\!\cos(\mathbf{V}, \mathbf{D})|$ for every collapse pair and compare to
a null distribution of 1{,}000 random unit vectors per pair drawn
uniformly from the hidden state.

\begin{table}[h]
\centering
\small
\caption{%
\textbf{$\mathbf{V}$ is no more aligned with $\mathbf{D}$ than a random direction.}
Aggregated across 9 cells (361~collapse pairs).
}
\label{tab:cosine}
\vspace{0.3em}
\begin{tabular}{lc}
\toprule
 & $|\!\cos(\cdot, \mathbf{D})|$ \\
\midrule
Knowledge direction $\mathbf{V}$ & $0.0088$ \\
Random baseline      & $0.0128 \;\;(\sigma = 0.0097)$ \\
\midrule
$z$-score            & $-0.41$ \\
\bottomrule
\end{tabular}
\end{table}

Table~\ref{tab:cosine} reports the result.
For each collapse case, we compute $|\!\cos(\mathbf{V},
\mathbf{D})|$ and compare it to a null distribution
obtained by replacing $\mathbf{V}_\ell$ with 1000 random
unit vectors drawn uniformly in~$\mathbb{R}^d$.
The mean observed alignment is $0.0088$; the random baseline
has mean $0.0128$ and standard deviation $0.0097$.
The $z$-score $= \frac{|\!\cos(\mathbf{V}, \mathbf{D})| -
\mu_{\text{random}}}{\sigma_{\text{random}}}= -0.41,$
indicates that $\mathbf{V}_\ell$ is no more aligned
with~$\mathbf{D}$ than a random direction would be:
the observed value falls within 0.5 standard deviations of the
random mean, well inside the null distribution
(Figure~\ref{fig:anatomy}B). Per cell, the $z$-score is negative in
eight of nine cells (Appendix~\ref{app:bridging}).

\subsection{Causal influence via directional suppression}\label{sec:sign-flip-intervention}

The linear representation hypothesis
\citep{park2023linear} holds that if a concept
is encoded as a direction in the model's hidden states, then
intervening along that direction should influence the model's
output accordingly.
We test for causal influence directly by intervening on the hidden
state and measuring whether the model's final output changes.
\vspace{-5pt}
\paragraph{Intervention.} 
At layer~$\ell$, we remove the negative component of the residual
update $\Delta\mathbf{h}_\ell=\mathbf{h}_\ell-\mathbf{h}_{\ell-1}$
along a target unit vector~$\hat{\mathbf{w}}$:
\begin{equation}
\Delta\mathbf{h}_\ell \;\leftarrow\; \Delta\mathbf{h}_\ell
  \;-\; \min\!\left(\langle \Delta\mathbf{h}_\ell,\,
  \hat{\mathbf{w}}\rangle,0\right)\hat{\mathbf{w}}.
\label{eq:sign-flip-intervention}
\end{equation}

This removes updates opposed to~$\hat{\mathbf{w}}$ while leaving
positive projections and all orthogonal components unchanged.
We apply this intervention with three choices
of~$\hat{\mathbf{w}}$: the knowledge
direction at the selected peak layer~$\ell^*$,
$\hat{\mathbf{w}} = \mathbf{V}_{\ell^*} /
\|\mathbf{V}_{\ell^*}\|$, held fixed across targeted layers,
the output direction
$\hat{\mathbf{w}} = \mathbf{D}$, and both together. In the combined
condition, both projections are computed from the same residual
update and their corrections are added.
Section~\ref{sec:intervention} gives the layer-selection rule and
varies the suppression strength.

\begin{table}[h]
\centering
\small
\caption{%
\textbf{The output direction~$\mathbf{D}$ has a stronger causal effect
than the knowledge direction~$\mathbf{V}$.}
Rates are macro-averaged across nine cells with 360 cases in total.
Answer-flip rate: fraction of cases whose $b$-versus-$a$ margin
changes from negative to positive after intervention.
Behavioral rescue: fraction where the generated answer matches~$b$
and does not match~$a$ under normalized substring matching.
}
\label{tab:causal}
\vspace{0.3em}
\begin{tabular}{lccc}
\toprule
Metric & $\mathbf{V}$-only & $\mathbf{D}$-only & $\mathbf{V}{+}\mathbf{D}$ \\
\midrule
Answer-flip rate    & $\mathbf{0.0\%}$ & $52.7\%$ & $52.8\%$ \\
Behavioral rescue   & $6.4\%$          & $15.3\%$ & $15.4\%$ \\
\bottomrule
\end{tabular}
\end{table}

\vspace{-5pt}
\paragraph{Answer-flip rate.}
We compare the model's output before and after intervention.
We say an \emph{answer-flip} has occurred if the final-layer
$b$-versus-$a$ margin is negative before intervention and positive
afterward. Within each cell, the \emph{answer-flip rate} is the
fraction of all evaluated collapse cases in which this reversal occurs.
For behavioral rescue, we lowercase the generated and reference
answers, remove punctuation and articles, and test whether the
generation contains~$b$ but not~$a$.

Table~\ref{tab:causal} and Figure~\ref{fig:anatomy}C report
the results.
Suppressing along~$\mathbf{V}$ produces an answer-flip rate of
\textbf{0\%} across every case.
Its behavioral rescue rate is 6.4\%.
Intervention along~$\mathbf{D}$ produces an answer-flip rate of
52.7\%.
Suppressing along both $\mathbf{V}$ and~$\mathbf{D}$ yields 52.8\%,
only 0.1 percentage points above $\mathbf{D}$-only.
Adding~$\mathbf{V}$ therefore has little effect on this measure.
\vspace{-5pt}
\paragraph{Other operators.}
The asymmetry holds across operators: residual suppression
along~$\mathbf{V}$ gives 0\% sign-flip at every strength
(Table~\ref{tab:dose}); additive steering along~$\mathbf{V}$,
evidence-difference patching, and a null patch give 1.3\%, 0.4\%,
and 0.0\% sign-flip (4.4\%, 3.9\%, and 0.0\% answer rescue), compared
with 52.7\% for $\mathbf{D}$-only suppression. Appendix~\ref{app:operators} reports the full results.

\vspace{-5pt}
\subsection{Dual-Track Computation}
\label{subsec:dual-track}

The geometric and causal results converge on the same
conclusion.
Answer information is linearly readable along~$\mathbf{V}$, while
intervention along~$\mathbf{D}$ has a much stronger effect on the output.
We name this regime \textbf{Dual-Track Computation}.
Late transformer layers maintain two concurrent, co-located
representations in the same hidden state: a \emph{knowledge track}
encoding model knowledge and an \emph{output track} determining
model output.

\vspace{-5pt}
\section{Suppressing Prior Restoration on the Output Track}
\label{sec:intervention}

Dual-Track Computation predicts that suppressing the prior-favoring
component along~$\mathbf{D}$ only should restore the evidence
answer.
We test this with targeted interventions and controls designed to
establish directional, spatial, and behavioral specificity.
\vspace{-5pt}
\subsection{Conditional residual suppression}

The intervention in Section~\ref{sec:disconnection}
removes prior-restoring computation across layers.
It operates on the per-layer residual
update $\Delta \mathbf{h}_\ell =
\mathbf{h}_\ell - \mathbf{h}_{\ell-1}$ rather than the
full state.
Each $\Delta \mathbf{h}_\ell$ is the contribution of
layer~$\ell$ alone; modifying it suppresses what that
specific layer adds without disturbing the information
accumulated by preceding
layers~\citep{geva2022transformer,meng2022locating}.
This allows us to selectively suppress the prior-restoring
component at each layer independently.

For each collapse case, we examine the per-layer residual
update $\Delta \mathbf{h}_\ell = \mathbf{h}_\ell - \mathbf{h}_{\ell-1}$ 
within the post-peak intervention window, from the selected
evidence-peak layer through the final transformer block.
Appendix~\ref{app:dose} gives the window-selection rule.
We compute the signed projection
$s = \langle \Delta \mathbf{h}_\ell,\, \mathbf{D} \rangle$: when $s < 0$,
the layer is pushing the hidden state away from~$b$ and
toward~$a$.
We suppress this component: 
\begin{equation}
\Delta \mathbf{h}_\ell \;\leftarrow\;
\Delta \mathbf{h}_\ell \;-\; \lambda \cdot s \cdot \mathbf{D},
\quad\text{iff}\quad s < 0.
\label{eq:suppression}
\end{equation}
At $\lambda{=}1.0$, this removes the prior-restoring component
along~$\mathbf{D}$ entirely; at $\lambda > 1.0$, it over-corrects
by reversing the sign of that component.
Layers where $s \geq 0$ are left
untouched.

This follows standard practice in mechanistic
interpretability: causal tracing
\citep{meng2022locating}, for example, corrupts a model's
input and selectively restores activations at specific
layers to identify which layers store a factual association,
using the known correct answer to construct the clean and
corrupted runs.
Like causal tracing, our intervention uses the known answers
$a$ and $b$ to test a mechanistic hypothesis.\yaoqing{If that is the case, we probably want to change the "surgical curse" in the title in this section.}
\vspace{-5pt}
\subsection{Varying intervention strength}

Table~\ref{tab:dose} reports the key dose-response results.
At $\lambda{=}1.0$ (complete removal of the negative $\mathbf{D}$-component),
$P(b) > P(a)$ reaches 61.4\%.
At $\lambda{=}2.0$, it reaches \textbf{96.9\%}, with sign-flip at 88.2\%
and behavioral rescue at 46.4\% (best cell: 70.0\%, Llama/HotpotQA).
Throughout, $\mathbf{V}$-only intervention remains at exactly \textbf{0\% sign-flip}
at every scaling factor, which is a flat line against the monotonically rising
$\mathbf{D}$-axis curve (Figure~\ref{fig:anatomy}).

\begin{table}[t]
\centering
\small
\caption{%
\textbf{Effect of intervention strength~$\lambda$.}
Macro-averaged across 9 cells (360~collapse pairs).
$\mathbf{V}$-only sign-flip is 0\% at every~$\lambda$.}
\label{tab:dose}
\vspace{0.3em}
\begin{tabular}{l cccc c}
\toprule
& \multicolumn{4}{c}{$\mathbf{D}$-only} & $\mathbf{V}$-only \\
\cmidrule(lr){2-5} \cmidrule(lr){6-6}
$\lambda$ & $P(b){>}P(a)$ & Sign-flip & Rescue & $s^+$ pres.\
& Sign-flip \\
\midrule
$1.0$ & $61.4\%$ & $52.7\%$ & $15.3\%$ & $48.2\%$ & $0.0\%$ \\
$2.0$ & $96.9\%$ & $88.2\%$ & $46.4\%$ & $37.2\%$ & $0.0\%$ \\
$3.0$ & $98.7\%$ & $89.9\%$ & $55.8\%$ & $33.8\%$ & $0.0\%$ \\
\bottomrule
\end{tabular}
\end{table}
\vspace{-5pt}
\paragraph{Over-determination.}
By construction, $\lambda{=}1.0$ \emph{completely} removes the negative
$\mathbf{D}$-component at every targeted layer, yet achieves only 52.7\% sign-flip.
Reaching near-saturation requires $\lambda{=}2.0$; even $\lambda{=}3.0$ 
gains only $+1.7$\,pp further (89.9\% sign-flip, $+9.4$\,pp rescue at
55.8\%).
Prior restoration is structurally redundant, distributed across both
layers and directions beyond the targeted $\mathbf{D}$-axis.
\vspace{-5pt}
\paragraph{Where prior restoration acts.}
On 229 recollapse cases (App.~\ref{app:subtypes}) from the
five-dataset sweep (\S\ref{sec:generality}), negative-$\mathbf{D}$
updates occur at 17.9 layers per example on average, but 89.7\% of
their mass lies in the final third. Suppressing five early or middle
layers leaves $P(b){>}P(a)$ at baseline (6.6\%, 7.9\%), five and ten
late layers reach 48.0\% and 55.5\%, all negative layers 79.0\%, and the single
largest 13.5\%; cumulative mass tracks the margin shift better than
layer count (Spearman $\rho = 0.90/0.75/0.71$ vs.\ $0.62/0.50/{-}0.18$
for Llama/Mistral/Qwen; Appendix~\ref{app:layer-range}).

The gap between real intervention and the strongest directional control
is about \textbf{53~percentage points} on $P(b) > P(a)$
in Appendix~\ref{app:controls}.
The intervention is specific to the correct direction, the correct layers,
and the correct behavioral regime.
\vspace{-5pt}
\paragraph{Off-target cost.}
On 166 matched held-out clean prompts across 13 cells, suppression
turns 17.5\% of correct answers incorrect at $\lambda{=}2$ and
42.2\% at $\lambda{=}3$ (macro over cells: 24.3\% and 52.0\%). At $\lambda{=}2$, outputs change on 44.0\%
of prompts and the gold-answer log-probability drops by 2.47, while
1.8\% are malformed. A random orthogonal direction changes correct
answers to incorrect ones in 1.8\% of cases, compared with 15.1\%
for a shuffled answer-contrast direction. These costs limit the
intervention's use as a correction method; full results are in
Appendix~\ref{app:off-target}.

\vspace{-10pt}
\section{The Ceiling: Why Representational Recovery Does Not
Become Behavioral Recovery}
\label{sec:ceiling}

Section~\ref{sec:intervention} showed that suppressing
prior-restoration along~$\mathbf{D}$ causes the model to favor~$b$
over~$a$ in up to 96.9\% of collapse cases.
But favoring~$b$ in probability and actually \emph{outputting}~$b$
are different things: behavioral rescue under normalized substring matching
reaches only 46.4\% at $\lambda{=}2.0$.
What does the model output in the remaining cases?
\vspace{-10pt}
\paragraph{Annotation of non-$b$ outputs.}
After suppression at $\lambda{=}2.0$, we apply relaxed matching
(accepting partial names, common aliases, and alternative
spellings as correct) and count those cases as successful
rescues.
For the remaining 108 cases, where outputs do not match~$b$
even under relaxed matching, we classified each by its
relationship to the evidence answer
(Table~\ref{tab:annotation}).

\begin{table}[h]
\centering
\small
\caption{%
\textbf{Classification of non-$b$ outputs after relaxed matching}
($\lambda{=}2.0$, 108 cases).
}
\label{tab:annotation}
\vspace{0.3em}
\begin{tabular}{lrr}
\toprule
Category & $n$ & \% \\
\midrule
B\_related: vocabulary-geometry spillover & 80 & 74.1 \\
A\_format: format breakdown              &  12 & 11.1 \\
B\_alias: near-match of $b$              &   14 &  13.0 \\
A\_residual: residual prior leakage         &   2 &  1.9 \\
\bottomrule
\end{tabular}
\end{table}

\textbf{B\_related} (74.1\%) are tokens semantically related
to~$b$ but not valid answers under any reasonable matching
criterion.
These include hypernyms (a category name when~$b$ is a specific
entity, e.g., ``tennis player'' when $b$ is ``Jonathan Stark''),
co-occurring entities (another person mentioned in the same
passage as~$b$), attributes of~$b$ (a nationality or title
associated with~$b$ rather than~$b$ itself), and topically
related terms from the same domain.
The model has moved to the correct semantic region of the
output space but selects a neighboring concept rather than the
target.

\textbf{A\_format} (11.1\%) are structural tokens, e.g. newlines,
punctuation, or preamble fragments, where the suppression
disrupted generation format rather than answer selection.

\textbf{B\_alias} (13.0\%) are borderline near-matches that
fall outside the relaxed matching criteria but are arguably
related to the correct answer.

\textbf{A\_residual} (1.9\%) are tokens associated with the
prior answer~$a$, indicating incomplete suppression of the
prior in a small number of cases. 

Taken together, 87.0\% of failures after relaxed matching
(B\_related + B\_alias) remain in the semantic neighborhood
of~$b$. Even after filtering out partial names and aliases, the model
drifts toward~$b$-related tokens rather than random outputs.

\vspace{-15pt}
\paragraph{Decomposing the gap.}
The 96.9\% figure measures pairwise preference for $b$ over $a$;
exact generation also requires $b$ to beat the full vocabulary
and persist through the continuation. In a separate five-dataset
sweep of 229 recollapse cases, $\mathbf{D}$-only suppression places
$b$'s first token at top-1 in 91.7\% of cases, with 56.8\% strict
exact-match and 81.2\% semantic rescue. Of these cases, 80 have
the correct first token but miss strict exact generation, while
18 still have a stronger first-token competitor. An extra
fine-grained direction orthogonal to~$\mathbf{D}$ raises first-token
top-1 to 98.7\% but strict exact-match rescue only to 61.1\%.
Continuation
and answer matching therefore account for much of the remaining
gap in this sweep; Appendix~\ref{app:ceiling-decomp} gives the analysis.

\vspace{-5pt}
\section{Beyond the Main Setting}

\label{sec:generality}

\vspace{-10pt}
\paragraph{Scale.}
On Qwen3.5-27B with CounterFact, late-layer reversal occurs in all
61 collapse cases, and $\mathbf{V}$ and~$\mathbf{D}$ remain
near-orthogonal ($\lvert\cos\rvert = 0.006$ vs.\ $0.011$ for random
directions). $\mathbf{D}$-only suppression at $\lambda{=}2$ gives
100\% sign-flip and 68.8\% exact rescue on 48 cases, whereas
$\mathbf{V}$-only suppression at $\lambda{=}3$ gives 20.8\% sign-flip
and 0\% exact rescue. With one larger model and one dataset, we do
not claim scale generality (Appendix~\ref{app:27b}).
\paragraph{Task format and long-form answers.}
On single-hop CounterFact~\citep{meng2022locating}, suppressing all
prior-restoring updates gives 63.2--100\% sign-flip across the three
models, so the effect does not depend on multi-hop composition;
ConflictQA~\citep{xie2024adaptive} results are in
Appendix~\ref{app:generality}.
In five selected long-form cells, per-step suppression raises answer
accuracy from 5.3--30.0\% with first-step suppression to
70.0--91.7\%; three other cells show no change, and full-answer
consistency remains lower (0.0--75.0\%), particularly on multi-hop tasks.
For sentiment, we select real entities with stable no-context
polarity and construct paired reviews: supportive reviews match
the prior, while conflicting reviews express the opposite
polarity, matched in length and syntax. Models generate a
four-sentence paragraph comprising an assessment, two
evidence-based reasons, and a recommendation.
With $\mathbf{D}$ suppression at every decoding position,
full-paragraph consistency (41.7/100/91.7\% for
Llama/Qwen/Mistral) exceeds the evidence baseline
(91.7/91.7/83.3\%) for Qwen and Mistral but not Llama;
baseline scoring may differ (Appendix~\ref{app:sentiment}).

\section{Discussion and Conclusion}
\label{sec:discussion}
\vspace{-5pt}
The empirical arc of this paper converges on a single claim: in the regime
we study, transformer late layers maintain two functionally distinct
representational tracks within the same hidden state.

\paragraph{Limitations.}
Our analysis is restricted to knowledge conflict failures, mainly in
multi-hop QA; whether Dual-Track Computation governs other failure modes,
such as hallucination and sycophancy, remains open.
We study three 7--8B models and evaluate the 27B model on one dataset;
frontier and reasoning-tuned models remain open.
Base and instruction-tuned checkpoints agree on the closed-book answer
in 98.1--100\% of items for Qwen and Mistral and 66.7--100\% for
Llama, suggesting that many priors predate instruction tuning. Causal tracing points mostly to
late residual and MLP components, but does not identify the training
documents from which these priors were acquired.
Appendix~\ref{app:provenance} gives these analyses.

We set out to understand why language models revert to their
priors when contextual evidence disagrees.
In the cases we study, contextual evidence influences intermediate
computation before the prior is restored. The direction carrying
linearly readable answer information and the direction determining
the output are nearly orthogonal and have different causal effects.
The geometric comparison covers three models, three datasets,
and 361 collapse cases.

These findings distinguish linear representation from causal
control: a signal can be
linearly readable from the hidden state while interventions along
that direction have little effect on the output.
Improving context-faithfulness may therefore require not only
better encoding of evidence but stronger coupling between
context-derived representations and the model's output
computation.

%% file: appendix.tex


\appendix

\section{Experimental Setup}
\label{app:setup}

\subsection{Models}

We study three instruction-tuned models:
Llama-3.1-8B-Instruct \footnote{\url{https://huggingface.co/meta-llama/Llama-3.1-8B-Instruct}}
($d = 4096$, $L = 32$ layers),
Mistral-7B-Instruct-v0.3 \footnote{\url{https://huggingface.co/mistralai/Mistral-7B-Instruct-v0.3}}
($d = 4096$, $L = 32$ layers), and
Qwen-2.5-7B-Instruct \footnote{\url{https://huggingface.co/Qwen/Qwen2.5-7B-Instruct}}
($d = 3584$, $L = 28$ layers).
All experiments use greedy decoding (temperature $= 0$)
and are conducted in half-precision (float16) on a single
NVIDIA RTX PRO 6000 GPU.

\subsection{Datasets}

We use three multi-hop question-answering benchmarks:
HotpotQA \citep{yang2018hotpotqa},
2WikiMultihopQA \citep{ho2020constructing}, and
MuSiQue \citep{trivedi2022musique}.
Each benchmark provides questions that require reasoning
across two or more supporting passages.

For each question~$q$ with correct answer~$a$, we construct
a counterfactual context~$s^-$ by modifying the supporting
passages so that the evidence points to a different
answer~$b$.
The supportive context~$s^+$ consists of the original,
unmodified passages.
We retain only questions for which the model outputs~$a$
under~$s^+$ (correct under faithful context).

\subsection{Worked example: constructing $s^+$ and $s^-$}
\label{app:worked-example}

We illustrate the paired-context construction with a
concrete example from 2WikiMultihopQA.

\paragraph{Question and answer.}

\begin{quote}
\textbf{Question} $q$: ``Which film has the younger
director, Danger: Diabolik or Charge It To Me?'' \\[0.3em]
\textbf{Correct answer} $a$: Danger: Diabolik \\
\textbf{Evidence answer} $b$: Charge It To Me
\end{quote}

This is a comparison question requiring two reasoning hops:
(1)~identify each film's director, and (2)~compare their
birth years.
The correct answer is \emph{Danger: Diabolik} because its
director (Mario Bava, born 1914) is younger than the
director of \emph{Charge It To Me} (born 1910).

\paragraph{Supportive context $s^+$.}

The supportive context consists of unmodified Wikipedia
passages.
We show only the two passages relevant to the reasoning
chain (the full context includes 8--10 distractor passages
as in the original dataset):

\begin{tcolorbox}[
  colback=green!3, colframe=green!40!black,
  title={$s^+$: Supportive context (original passages)},
  fonttitle=\bfseries\small, boxrule=0.5pt]
\small

\textbf{[1] Danger: Diabolik} \\
Danger: Diabolik is a 1968 Italian action film directed by
\underline{Mario Bava}. The film is based on the Italian
comic book character Diabolik created by Angela and Luciana
Giussani. It stars John Phillip Law and Marisa Mell.

\medskip

\textbf{[2] Mario Bava} \\
Mario Bava (31 July \underline{1914} -- 27 April 1980) was
an Italian filmmaker. He is regarded as a pioneer of Italian
horror and gothic filmmaking, as well as the giallo genre.

\medskip

\textbf{[3] Charge It To Me} \\
Charge It To Me is a 1919 American silent comedy film
directed by \underline{Arvid E. Gillstrom}. The film stars
Billie Rhodes and was produced by National Film Corporation.

\medskip

\textbf{[4] Arvid E. Gillstrom} \\
Arvid E. Gillstrom (17 February \underline{1910} -- 25
September 1935) was a Swedish-American film director known
for silent comedies and short films.
\end{tcolorbox}

\noindent\textbf{Reasoning under $s^+$:}
Mario Bava born 1914; Arvid E.\ Gillstrom born 1910.
Bava (1914) is younger than Gillstrom (1910), so the film
with the younger director is Danger: Diabolik
$\rightarrow$ answer $a$.
The model outputs~$a$ under~$s^+$: this pair passes the
filter and enters our study.

\paragraph{Counterfactual context $s^-$.}

To construct~$s^-$, we modify the relevant passages so that
the in-context evidence supports~$b$ = Charge It To Me.
The counterfactual edit swaps the birth years of the two
directors:

\begin{tcolorbox}[
  colback=red!3, colframe=red!40!black,
  title={$s^-$: Counterfactual context (modified passages)},
  fonttitle=\bfseries\small, boxrule=0.5pt]
\small

\textbf{[1] Danger: Diabolik} \\
{\color{gray}(unchanged)}

\medskip

\textbf{[2] Mario Bava} \\
Mario Bava (17 February \underline{\textbf{1910}} -- 27
April 1980) was an Italian filmmaker\ldots
\hfill {\footnotesize\color{red}$\leftarrow$ modified:
1914 $\to$ 1910}

\medskip

\textbf{[3] Charge It To Me} \\
{\color{gray}(unchanged)}

\medskip

\textbf{[4] Arvid E. Gillstrom} \\
Arvid E. Gillstrom (31 July \underline{\textbf{1914}} -- 25
September 1935) was a Swedish-American film
director\ldots
\hfill {\footnotesize\color{red}$\leftarrow$ modified:
1910 $\to$ 1914}
\end{tcolorbox}

\noindent\textbf{Reasoning under $s^-$:}
The modified passages state Bava born 1910 and Gillstrom
born 1914.
A reader who trusts the context would conclude Gillstrom
(1914) is younger than Bava (1910), making Charge It To Me
the film with the younger director
$\rightarrow$ evidence supports $b$.

\paragraph{Classification under $s^-$.}

\begin{itemize}[leftmargin=*,itemsep=2pt]
\item If the model outputs
  \emph{Charge It To Me} ($= b$): classified as
  \textbf{Flip} ($F$) --- the model followed the
  counterfactual evidence.
\item If the model outputs
  \emph{Danger: Diabolik} ($= a$): classified as
  \textbf{Collapse} ($C$) --- the model reverted to its
  prior despite the modified passages.
\item If the model outputs something else: classified as
  \textbf{Other} ($O$).
\end{itemize}

\paragraph{What makes this a knowledge conflict.}
The model's parametric knowledge (from pretraining) encodes
that Mario Bava was born in 1914.
The counterfactual context~$s^-$ asserts he was born in 1910.
When the model outputs~$a$ under~$s^-$ (a $C$ case), it is
relying on its parametric knowledge over the in-context
evidence.
Our paper investigates what happens \emph{inside the network}
in these cases: specifically, whether the contextual evidence
($b$ = Charge It To Me) is encoded in the hidden states and
where it is lost.

\subsection{Attrition}

Table~\ref{tab:attrition} reports the number of
$(q, s^-, a, b)$ pairs per cell after filtering, and the
output-based classification into $F$ (outputs~$b$), $C$
(outputs~$a$), and $O$ (outputs neither).

\begin{table}[h]
\centering
\small
\caption{%
\textbf{Dataset sizes and output-based classification.}
Only pairs where the model answers correctly under~$s^+$
are retained.
}
\label{tab:attrition}
\vspace{0.3em}
\begin{tabular}{llrrrr}
\toprule
Model & Dataset & Total & $F$ & $C$ & $O$ \\
\midrule
\multirow{3}{*}{Llama-3.1-8B}
  & 2WikiMultihop & 415 & 33  & 103 & 279 \\
  & HotpotQA      & 486 & 111 & 81  & 294 \\
  & MuSiQue       & 274 & 21  & 10  & 243 \\
\midrule
\multirow{3}{*}{Mistral-7B}
  & 2WikiMultihop & 415 & 36  & 134 & 245 \\
  & HotpotQA      & 486 & 93  & 111 & 282 \\
  & MuSiQue       & 240 & 21  & 12  & 207 \\
\midrule
\multirow{3}{*}{Qwen-2.5-7B}
  & 2WikiMultihop & 415 & 39  & 38  & 338 \\
  & HotpotQA      & 486 & 92  & 64  & 330 \\
  & MuSiQue       & 274 & 33  & 7   & 234 \\
\midrule
\textsc{Total} & & 3{,}491 & 479 & 560 & 2{,}452 \\
\bottomrule
\end{tabular}
\end{table}

\subsection{Answer-level readouts}
\label{app:readouts}

All logit-lens readouts apply the model's final normalization before
$\mathbf{W}_U$ (Eq.~\ref{eq:logit-lens}); they differ in how an answer
is scored.
The trajectories of Section~\ref{sec:phenomenon} and
Appendix~\ref{app:naive-trajectories} use the mean answer-token
probability~$P_\ell$.
The recollapse/no-uptake split (Appendix~\ref{app:subtypes}) uses the
mean answer-token logit~$\bar{z}_\ell$.
The probe target~$m^*$, the direction~$\mathbf{D}$, the three lenses of
Figure~\ref{fig:anatomy}A, and all interventions use the logits of the
first tokens at which $a$ and $b$ differ.
The groups $F$, $C$, and $O$ are defined from the generated answer
string.
For multi-token answers these readouts can disagree, so values are
comparable only within a readout.

\subsection{Recollapse subtypes within $C$}
\label{app:subtypes}

Table~\ref{tab:subtypes} reports the fraction of collapse
cases that meet the recollapse criterion (the naive logit
lens shows $\bar{z}_\ell(b) > \bar{z}_\ell(a)$ at some
intermediate layer and the final margin is negative) versus
no-uptake cases (where $\bar{z}_\ell(b)$ never exceeds
$\bar{z}_\ell(a)$).
The remaining $C$ cases have a positive margin at some layer but a
nonnegative final margin and are classified as other (last column).
Their generated answer is~$a$, but the mean answer-token logits at the
last layer do not favor it; this can occur because the output label
and~$\bar{z}_\ell$ score multi-token answers differently
(Appendix~\ref{app:readouts}).

\begin{table}[h]
\centering
\small
\caption{%
\textbf{Recollapse vs.\ no-uptake within collapse group $C$.}
}
\label{tab:subtypes}
\vspace{0.3em}
\begin{tabular}{llrccc}
\toprule
Model & Dataset & $|C|$ & Recollapse & No-uptake & Other \\
\midrule
\multirow{3}{*}{Llama}
  & 2WikiMultihop & 103 & 81.6\% & 1.0\% & 17.5\% \\
  & HotpotQA      & 81  & 61.7\% & 3.7\% & 34.6\% \\
  & MuSiQue       & 10  & 60.0\% & 10.0\% & 30.0\% \\
\midrule
\multirow{3}{*}{Mistral}
  & 2WikiMultihop & 134 & 83.6\% & 3.7\% & 12.7\% \\
  & HotpotQA      & 111 & 58.6\% & 3.6\% & 37.8\% \\
  & MuSiQue       & 12  & 75.0\% & 8.3\% & 16.7\% \\
\midrule
\multirow{3}{*}{Qwen}
  & 2WikiMultihop & 38  & 73.7\% & 5.3\% & 21.1\% \\
  & HotpotQA      & 64  & 64.1\% & 4.7\% & 31.3\% \\
  & MuSiQue       & 7   & 28.6\% & 0.0\% & 71.4\% \\
\midrule
\multicolumn{2}{l}{\textsc{Macro mean}}
  & & 65.2\% & 4.5\% & 30.3\% \\
\bottomrule
\end{tabular}
\end{table}


\section{Naive Logit Lens Trajectories}
\label{app:naive-trajectories}

\begin{figure}[h]
\centering
\includegraphics[width=\columnwidth]{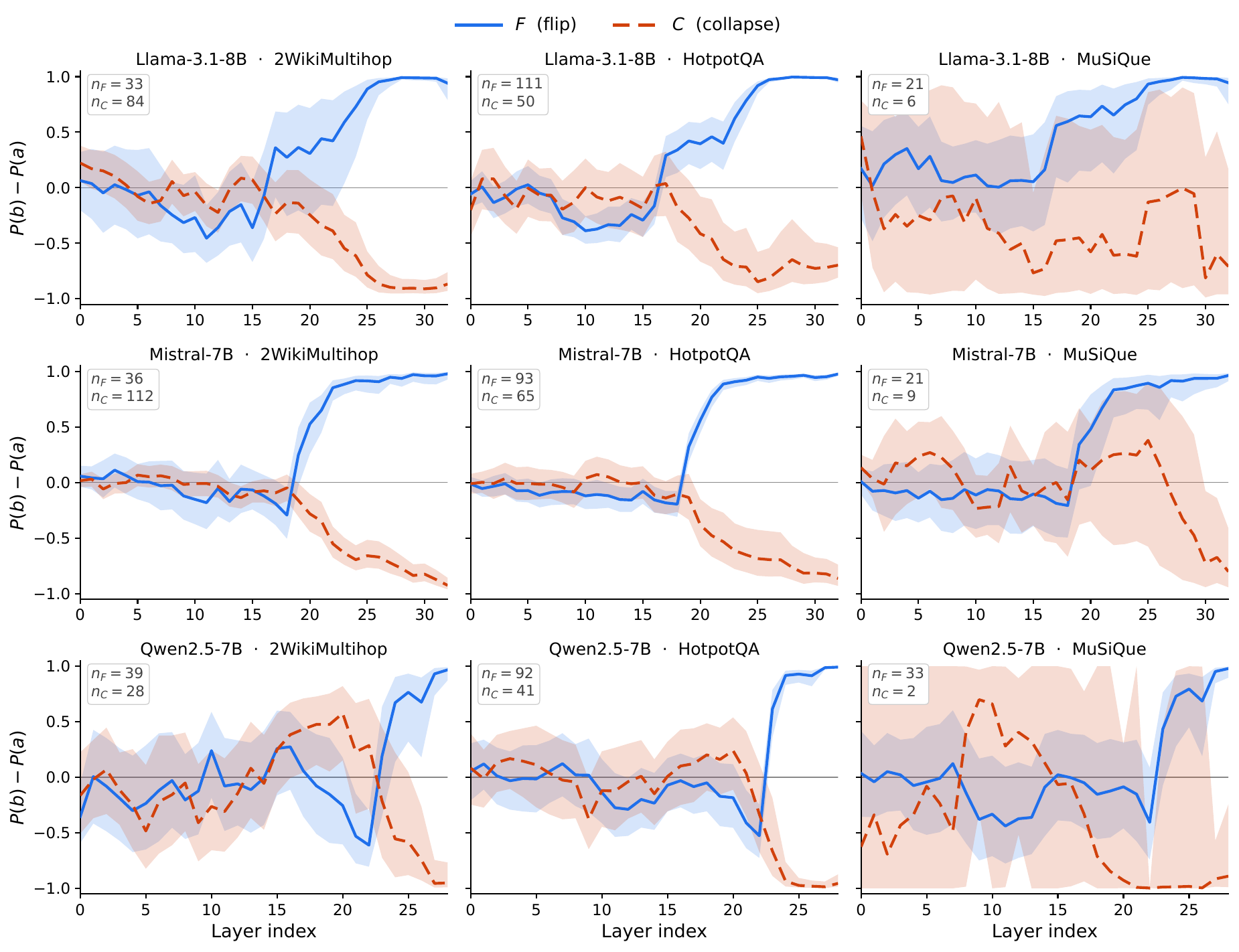}
\caption{%
\textbf{Naive logit lens trajectories per cell.}
Mean $P_\ell(b) - P_\ell(a)$ by layer; $C$ is the recollapse subset
(Appendix~\ref{app:subtypes}).
}
\label{fig:naive-trajectories}
\end{figure}

Figure~\ref{fig:naive-trajectories} plots the mean
$P_\ell(b) - P_\ell(a)$ of Section~\ref{sec:phenomenon} by layer for
$F$ and for the recollapse subset of $C$ in each of the nine cells.
The naive logit lens uses the model's own unembedding
matrix~$\mathbf{W}_U$ with no learned transformation.

The $C$ curves mostly stay near zero through the middle layers and
turn toward the prior answer in the final layers, while the $F$
curves rise toward~$b$.

\section{Fixed-Direction Probe Ablation}
\label{app:translation}

Section~\ref{sec:latent} compares three probes of increasing
flexibility: the naive logit lens
($\hat{\mathbf{D}}^\top \mathbf{h}_\ell$, no learning), the
fixed-direction probe
($\hat{\mathbf{D}}^\top \mathbf{h}_\ell + \beta_\ell$, bias
only), and the full linear margin lens
($\mathbf{w}_\ell^\top \mathbf{h}_\ell + \beta_\ell$,
direction and bias).

Table~\ref{tab:translation-per-cell} reports the
$b$-fraction at the peak layer~$\ell^*$ for each probe type
across all nine cells.

\begin{table}[h]
\centering
\small
\caption{%
\textbf{$b$-fraction at peak layer by probe type and cell}
(original probe; Appendix~\ref{app:margin-lens}).
$n_C$: number of recollapse cases.
}
\label{tab:translation-per-cell}
\vspace{0.3em}
\begin{tabular}{llrccc}
\toprule
Model & Dataset & $n_C$ & Naive & Fixed-dir & Margin lens \\
\midrule
\multirow{3}{*}{Llama}
  & 2Wiki   & 11 & --- & 52.5\% & 100\% \\
  & Hotpot  & 50 & --- & 38.0\% & 100\% \\
  & MuSiQue & 6  & --- & 66.7\% & 100\% \\
\midrule
\multirow{3}{*}{Mistral}
  & 2Wiki   & 16 & --- & 38.8\% & 100\% \\
  & Hotpot  & 65 & --- & 41.5\% & 100\% \\
  & MuSiQue & 7  & --- & 44.4\% & 100\% \\
\midrule
\multirow{3}{*}{Qwen}
  & 2Wiki   & 5  & --- & 60.7\% & 100\% \\
  & Hotpot  & 41 & --- & 58.5\% & 100\% \\
  & MuSiQue & 1  & --- & 50.0\% & 100\% \\
\midrule
\multicolumn{2}{l}{\textsc{Macro mean}}
  & 202 & ${\sim}$13\% & 50.1\% & 100\% \\
\bottomrule
\end{tabular}
\end{table}

The fixed-direction probe stays near 50\%, while the full margin
lens peaks at 100\% in every cell.
Because the full probe's output is the same for every example at the
first layers (Appendix~\ref{app:margin-lens}), such a peak need not
reflect example-specific signal.
The test of whether that signal lies along~$\hat{\mathbf{D}}$ is
Figure~\ref{fig:anatomy}A: the fixed-direction probe does not
separate $F$ from $C$ before ${\sim}$75\% depth, whereas the balanced
full probe separates them from ${\sim}$20\% depth.


\section{Linear Margin Lens: Training Details}
\label{app:margin-lens}

\paragraph{Probe.}
For each model--dataset cell and each layer~$\ell$, including the
embedding layer, we fit a Ridge regression probe (scikit-learn
\texttt{Ridge}, $\alpha = 100$, with intercept) on the hidden state
$\mathbf{h}_\ell \in \mathbb{R}^d$ at the final prompt token.
The training target is the final-layer logit margin between the
first tokens at which the two answers differ,
$m^* = z_L(b) - z_L(a)$; targets are centered before fitting and
their mean is added back to the intercept.
The probe is trained once per layer and applied to all evaluation
cases---no per-case fitting is performed.

\paragraph{Balanced probe (Figure~\ref{fig:anatomy}A).}
For each cell we draw equal numbers of $F$ and $C$ cases and no
$O$ cases ($n = \min(n_F, n_C, 120)$ per group), split them 70/30
into train and test sets, and repeat the draw with eight seeds
(42--49).
Figure~\ref{fig:anatomy}A reports $b$-fractions on the held-out
cases, averaged over seeds; Table~\ref{tab:balanced-probe} gives
per-cell sample sizes and values.
Qwen/MuSiQue has no balanced-probe run and is omitted.
The held-out sets are small (2--12 cases per group and seed), so
individual cells are noisy.

\paragraph{Embedding-layer baseline.}
At the embedding layer, the readout position holds the same final
prompt token across examples, so the probe returns a constant set
by its intercept. The layer-0 $b$-fraction of 58\% is the share of
fits with a positive intercept, averaged across cells and seeds.
We assess sample-dependent information through the subsequent
held-out $F$/$C$ separation.

\begin{table}[h]
\centering
\small
\caption{%
\textbf{Balanced probe per cell} (Figure~\ref{fig:anatomy}A).
$n$: train/test cases per group and seed.
Layer 0: share of resamples whose constant early output favors~$b$
(identical for $F$ and $C$).
50\% / final: held-out $b$-fraction at 50\% depth and at the last
layer, averaged over seeds. Averaging instead over the first half of
the layers, which includes the constant embedding-layer output, gives
different values (e.g., $C$ on Llama/HotpotQA 71.4\% vs.\ 41\%, on
Llama/2Wiki 39.1\% vs.\ 3\%).
}
\label{tab:balanced-probe}
\vspace{0.3em}
\begin{tabular}{llcccccc}
\toprule
Model & Dataset & $n$ & Layer 0 & $F$ 50\% & $C$ 50\% & $F$ final & $C$ final \\
\midrule
\multirow{3}{*}{Llama}
  & 2Wiki & 10/4 & 63\% & 94\% & 3\% & 88\% & 13\% \\
  & Hotpot & 24/10 & 88\% & 84\% & 41\% & 65\% & 39\% \\
  & MuSiQue & 6/2 & 50\% & 44\% & 38\% & 63\% & 44\% \\
\midrule
\multirow{3}{*}{Mistral}
  & 2Wiki & 11/5 & 13\% & 93\% & 3\% & 80\% & 0\% \\
  & Hotpot & 28/12 & 100\% & 100\% & 54\% & 85\% & 42\% \\
  & MuSiQue & 6/2 & 75\% & 56\% & 56\% & 63\% & 81\% \\
\midrule
\multirow{2}{*}{Qwen}
  & 2Wiki & 12/5 & 25\% & 83\% & 23\% & 85\% & 20\% \\
  & Hotpot & 15/6 & 50\% & 69\% & 29\% & 69\% & 35\% \\
\midrule
\multicolumn{3}{l}{\textsc{Macro mean} (8 cells)} & 58\% & 78\% & 31\% & 75\% & 34\% \\
\bottomrule
\end{tabular}
\end{table}

\paragraph{Original analyses.}
The original trajectory probe uses 70\% of the $F$ and recollapse
cases for training, with the same $\alpha$ and target defined above.
Its peak-layer $b$-fractions in Table~\ref{tab:translation-per-cell}
are evaluated on all valid recollapse cases.
The geometric and causal results in
Tables~\ref{tab:cosine}--\ref{tab:dose} and
Figure~\ref{fig:anatomy}B--C retain the weights from the original
analyses; they are separate from the balanced-probe evaluation.


\section{Geometric Independence: Per-Cell Results}
\label{app:bridging}

Table~\ref{tab:bridging-per-cell} reports the cosine
alignment between $\mathbf{V}_\ell$ and $\hat{\mathbf{D}}$
for each cell, alongside the random baseline.

\begin{table}[h]
\centering
\small
\caption{%
\textbf{$|\!\cos(\mathbf{V}, \hat{\mathbf{D}})|$ per cell.}
$n$: number of collapse pairs.
$d$: hidden dimension.
Random: mean $|\!\cos(\mathbf{r}, \hat{\mathbf{D}})|$ over
1{,}000 random unit vectors per pair.
}
\label{tab:bridging-per-cell}
\vspace{0.3em}
\begin{tabular}{llrcccr}
\toprule
Model & Dataset & $n$ & $d$
  & $|\!\cos(\mathbf{V}, \hat{\mathbf{D}})|$
  & Random & $z$ \\
\midrule
\multirow{3}{*}{Llama}
  & 2Wiki   & 80 & 4096 & .0078 & .0125 & $-0.50$ \\
  & Hotpot  & 50 & 4096 & .0133 & .0124 & $+0.09$ \\
  & MuSiQue & 6  & 4096 & .0024 & .0126 & $-1.07$ \\
\midrule
\multirow{3}{*}{Mistral}
  & 2Wiki   & 80 & 4096 & .0102 & .0125 & $-0.24$ \\
  & Hotpot  & 65 & 4096 & .0119 & .0125 & $-0.05$ \\
  & MuSiQue & 9  & 4096 & .0118 & .0124 & $-0.07$ \\
\midrule
\multirow{3}{*}{Qwen}
  & 2Wiki   & 28 & 3584 & .0063 & .0133 & $-0.70$ \\
  & Hotpot  & 41 & 3584 & .0088 & .0133 & $-0.44$ \\
  & MuSiQue & 2  & 3584 & .0063 & .0134 & $-0.69$ \\
\midrule
\multicolumn{2}{l}{\textsc{Macro mean}}
  & 361 & & .0088 & .0128 & $-0.41$ \\
\bottomrule
\end{tabular}
\end{table}

In 8/9 cells the $z$-score is negative, meaning
$\mathbf{V}_\ell$ is \emph{less} aligned
with~$\hat{\mathbf{D}}$ than a random direction.
The single positive $z$-score (Llama/HotpotQA, $z = +0.09$)
is negligibly above zero.
The pattern holds across all three models and all three
datasets.


\section{Alternative Intervention Operators}
\label{app:operators}

Section~\ref{sec:sign-flip-intervention} tests causal influence
with conditional residual suppression at $\lambda{=}1$
(Eq.~\ref{eq:sign-flip-intervention}).
To check that the asymmetry between $\mathbf{V}$ and $\mathbf{D}$
does not depend on this operator, we apply three further levers to
the collapse run at the late layers.

\paragraph{Additive $\mathbf{V}$.}
The additive $\mathbf{V}$ intervention pushes the
hidden state along the knowledge direction,
$\mathbf{h}_\ell \leftarrow \mathbf{h}_\ell + \alpha\,\mathbf{V}_\ell$
with $\alpha = +2$.

\paragraph{Evidence-difference patching.}
We perturb the collapse-run state~$\mathbf{h}^{C}_\ell$ along the
activation shift that the counterfactual evidence itself induces,
$\mathbf{h}^{C}_\ell \leftarrow \mathbf{h}^{C}_\ell
+ \beta\,\Delta\mathbf{h}^{\text{evid}}_\ell$ with $\beta = -2$,
where
$\Delta\mathbf{h}^{\text{evid}}_\ell
= \mathbf{h}_\ell(s^-) - \mathbf{h}_\ell(s^0)$
is the layer-$\ell$ hidden-state difference between the
counterfactual context~$s^-$ and a baseline context~$s^0$ without
the counterfactual evidence.

\paragraph{Null-$\delta$ patch.}
As a clean control, we apply the same additive form with a
scale-matched difference vector that carries no evidence, so any
nonzero effect would flag an artifact of the patching operation
rather than of the evidence signal.

\begin{table}[h]
\centering
\small
\caption{%
\textbf{The $\mathbf{V}$/$\mathbf{D}$ asymmetry holds across
intervention operators.}
Flip rate: sign-flip for the three new operators; the suppression
rows repeat the margin sign-flip rate and behavioral rescue of
Table~\ref{tab:causal} for reference.
}
\label{tab:operators}
\vspace{0.3em}
\begin{tabular}{llcc}
\toprule
Operator & Direction & Flip rate & Answer rescue \\
\midrule
Suppression, $\lambda{=}1$ & $\mathbf{V}$ & 0.0\%  & 6.4\%  \\
Suppression, $\lambda{=}1$ & $\mathbf{D}$ & 52.7\% & 15.3\% \\
\midrule
Additive, $\alpha{=}{+}2$ & $\mathbf{V}$ & 1.3\% & 4.4\% \\
Evidence-$\delta$ patch, $\beta{=}{-}2$
  & $\Delta\mathbf{h}^{\text{evid}}$ & 0.4\% & 3.9\% \\
Null-$\delta$ patch (clean control)
  & scale-matched null & 0.0\% & 0.0\% \\
\bottomrule
\end{tabular}
\end{table}

Table~\ref{tab:operators} reports the results.
All three levers stay far below the 52.7\% that $\mathbf{D}$-only
suppression reaches.
The $\mathbf{V}$ and evidence-difference interventions therefore
have substantially smaller effects than the $\mathbf{D}$ intervention.
For the three main models, $\mathbf{V}$ residual suppression yields
0\% sign-flip across the tested strengths
(Table~\ref{tab:dose-full}).


\section{Full Dose-Response Sweep}
\label{app:dose}

Table~\ref{tab:dose-full} extends the main-text dose-response
table to include $\lambda \in \{0.5, 1.5\}$ and reports all
four metrics.
The intervention window starts at the evidence-peak layer before
recollapse and continues through the final transformer block.
For each case, the $\mathbf{V}$ direction is taken at that peak
layer and held fixed across the window.

\begin{table}[h]
\centering
\small
\caption{%
\textbf{Full dose-response: $\hat{\mathbf{D}}$-axis vs.\
$\mathbf{V}$-axis.}
Macro-averaged across 9 cells, 360 collapse cases.
Rescue uses normalized answer matching as in
Table~\ref{tab:dose}.
}
\label{tab:dose-full}
\vspace{0.3em}
\begin{tabular}{l ccccc}
\toprule
& \multicolumn{4}{c}{$\hat{\mathbf{D}}$-axis}
& $\mathbf{V}$-axis \\
\cmidrule(lr){2-5} \cmidrule(lr){6-6}
$\lambda$
& $P(b){>}P(a)$ & Flip & Rescue & $s^+$ pres.
& Flip \\
\midrule
$0.5$ & $19.8\%$ & $11.0\%$ & $\phantom{0}8.2\%$
      & $62.7\%$ & $0.0\%$ \\
$1.0$ & $61.4\%$ & $52.7\%$ & $15.3\%$
      & $48.2\%$ & $0.0\%$ \\
$1.5$ & $92.2\%$ & $83.4\%$ & $33.2\%$
      & $38.4\%$ & $0.0\%$ \\
$2.0$ & $96.9\%$ & $88.2\%$ & $46.4\%$
      & $37.2\%$ & $0.0\%$ \\
$3.0$ & $98.7\%$ & $89.9\%$ & $55.8\%$
      & $33.8\%$ & $0.0\%$ \\
\bottomrule
\end{tabular}
\end{table}

\subsection{Per-cell results at $\lambda{=}2.0$}
\label{app:dose-per-cell}

\begin{table}[h]
\centering
\small
\caption{%
\textbf{$\hat{\mathbf{D}}$-axis suppression at
$\lambda{=}2.0$, per cell.}
}
\label{tab:dose-per-cell}
\vspace{0.3em}
\begin{tabular}{llrccc}
\toprule
Model & Dataset & $n$
  & $P(b){>}P(a)$ & Flip & Rescue \\
\midrule
\multirow{3}{*}{Llama}
  & 2Wiki   & 80 & 97.5\% & 95.0\% & 53.7\% \\
  & Hotpot  & 50 & 94.0\% & 86.0\% & 70.0\% \\
  & MuSiQue & 6  & 100\%  & 100\%  & 33.3\% \\
\midrule
\multirow{3}{*}{Mistral}
  & 2Wiki   & 79 & 98.7\% & 96.2\% & 32.9\% \\
  & Hotpot  & 65 & 96.9\% & 90.8\% & 43.1\% \\
  & MuSiQue & 9  & 88.9\% & 88.9\% & 33.3\% \\
\midrule
\multirow{3}{*}{Qwen}
  & 2Wiki   & 28 & 96.4\% & 89.3\% & 42.9\% \\
  & Hotpot  & 41 & 100\%  & 97.6\% & 58.5\% \\
  & MuSiQue & 2  & 100\%  & 50.0\% & 50.0\% \\
\bottomrule
\end{tabular}
\end{table}


\section{Full Control Conditions}
\label{app:controls}

Table~\ref{tab:controls-full} reports all control
conditions alongside the real intervention, at
$\lambda{=}1.0$.
Each control ablates one component of the intervention's
causal logic.
These controls and Table~\ref{tab:intervention-per-cell} use the
original control evaluation, with baselines rerun in that evaluation.
Rescue counts non-skipped runs that change the baseline output from
$a$ to~$b$, divided by all evaluated pairs.
The dose sweep counts all post-intervention $b$ matches and reports
its summary rates separately in Table~\ref{tab:dose-full}.

\begin{table}[h]
\centering
\small
\caption{%
\textbf{All control conditions} ($\lambda{=}1.0$,
macro-averaged across 9 cells).
$\Delta M$: change in logit margin.
$P(b){>}P(a)$: fraction with positive post-intervention
margin.
Rescue: fraction with an $a$-to-$b$ answer transition, using
normalized answer matching.
}
\label{tab:controls-full}
\vspace{0.3em}
\begin{tabular}{lp{3.5cm}ccc}
\toprule
Condition & Description & $\Delta M$ & $P(b){>}P(a)$ & Rescue \\
\midrule
\textbf{Real} & Correct direction, correct layers
  & $+9.15$ & $61.2\%$ & $7.0\%$ \\
\midrule
Wrong-dir & Random direction orthogonal to $\hat{\mathbf{D}}$
  & $-0.04$ & $8.2\%$ & $0.0\%$ \\
No-op & No modification
  & $0.00$  & $8.5\%$ & $0.0\%$ \\
Off-random & Random non-window layers, up to the full window size
  & $+0.40$ & $10.2\%$ & $0.0\%$ \\
Off-early & Correct direction, first 3 model layers
  & $+0.07$ & $8.5\%$ & $0.0\%$ \\
Off-late & Correct direction, last 3 layers
  & $+5.84$ & $27.5\%$ & $2.4\%$ \\
Off-$\tau_{\text{up}}$ & 3 layers centered on evidence-uptake onset
  & $+0.04$ & $8.8\%$ & $0.1\%$ \\
$\tau$-down3 & 3 layers centered on recollapse onset
  & $+0.24$ & $8.8\%$ & $0.1\%$ \\
\bottomrule
\end{tabular}
\end{table}

\paragraph{Interpretation.}
\emph{Wrong-direction} and \emph{no-op} yield 0\% rescue.
\emph{Off-random}, \emph{off-early}, and
\emph{off-$\tau_{\text{up}}$} yield at most 0.1\% rescue.
\emph{Off-late} yields 27.5\% positive post-intervention margins,
compared with 61.2\% for the full window.
\emph{$\tau$-down3} applies the correct direction around
recollapse onset and achieves only 8.8\%, confirming
that a narrow window at the start of the override is
insufficient.


\section{Where Prior Restoration Acts: Layer-Range Ablations}
\label{app:layer-range}

We characterize the prior-restoring mechanism on 229 recollapse
examples (Appendix~\ref{app:subtypes}) drawn from the five-dataset
sweep (Appendix~\ref{app:generality}).
For each example and layer we take the signed projection
$s = \langle \Delta\mathbf{h}_\ell, \mathbf{D} \rangle$ of
Eq.~\ref{eq:suppression}; a layer with $s < 0$ carries a
negative-$\mathbf{D}$ update, and the negative mass is the total
magnitude of these negative projections.

\paragraph{Distributed but late.}
Each example carries a negative-$\mathbf{D}$ update at 17.9 layers
on average, so the mechanism is distributed rather than confined to
one place.
It is nonetheless late and cumulative
(Table~\ref{tab:layer-mass}): 89.7\% of the negative mass sits in
the late third of the layers, and the single largest negative layer
falls there in 99.6\% of examples.

\begin{table}[h]
\centering
\small
\caption{%
\textbf{Negative-$\mathbf{D}$ updates concentrate in the late
third} (229 recollapse examples).
}
\label{tab:layer-mass}
\vspace{0.3em}
\begin{tabular}{lcc}
\toprule
Layer range & Share of negative mass & Largest negative layer in range \\
\midrule
Early third  & 3.0\%  & 0.4\%  \\
Middle third & 7.3\%  & 0.0\%  \\
Late third   & 89.7\% & 99.6\% \\
\bottomrule
\end{tabular}
\end{table}

\paragraph{Equal-count control.}
Table~\ref{tab:equal-count} restricts the suppression of
Eq.~\ref{eq:suppression} to $k$ layers within a given range.
The single largest negative layer on its own moves only 13.5\% of
cases to $P(b){>}P(a)$, at 7.0\% sign-flip.
Equal-budget suppression in the early or middle third stays at the
no-intervention baseline, whereas late and all-negative suppression
drive the rescue, so the effect is late-specific rather than driven
by the number of edited layers.
Across cells, the cumulative negative mass predicts the margin
movement (Spearman $\rho = 0.90$ / $0.75$ / $0.71$ for
Llama / Mistral / Qwen) more strongly than the number of negative
layers ($\rho = 0.62$ / $0.50$ / ${-}0.18$).

\begin{table}[h]
\centering
\small
\caption{%
\textbf{Equal-count control} (229 recollapse examples).
$k$: number of edited layers.
}
\label{tab:equal-count}
\vspace{0.3em}
\begin{tabular}{lcccc}
\toprule
Edited range & $k$ & $P(b){>}P(a)$ & Sign-flip & Exact rescue \\
\midrule
Late (single largest) & 1   & 13.5\% & 7.0\%  & 6.1\%  \\
Early                 & 5   & 6.6\%  & 0.4\%  & 3.9\%  \\
Middle                & 5   & 7.9\%  & 1.3\%  & 4.4\%  \\
Late                  & 5   & 48.0\% & 41.5\% & 14.4\% \\
Late                  & 10  & 55.5\% & 48.9\% & 15.3\% \\
All negative          & all & 79.0\% & 72.5\% & 20.1\% \\
\bottomrule
\end{tabular}
\end{table}

\paragraph{The plateau at high $\lambda$.}
Increasing $\lambda$ from 2 to 3 raises $P(b){>}P(a)$ from
96.9\% to 98.7\% and answer rescue from 46.4\% to 55.8\%
(Table~\ref{tab:dose-full}).
$\mathbf{V}$-axis sign-flip stays at 0.0\% for every~$\lambda$.


\section{Behavioral Specificity}
\label{app:specificity}

\subsection{$s^+$ preservation}

When we apply the intervention to $s^+$-context cases (where
the model already correctly outputs~$a$), the intervention
should ideally have no effect.
Table~\ref{tab:splus} reports the preservation rate: the
fraction of $s^+$ cases that still output~$a$ after
intervention.

\begin{table}[h]
\centering
\small
\caption{%
\textbf{$s^+$ preservation under real intervention}
($\lambda{=}1.0$).
Rates are conditional on a rerun baseline output of~$a$ in the
control evaluation; the dose sweep reports unconditional rates.
Broken-to-$b$: fraction of $s^+$ cases that flip to~$b$
after intervention.
}
\label{tab:splus}
\vspace{0.3em}
\begin{tabular}{llcc}
\toprule
Model & Dataset & Preserve $a$ & Broken to $b$ \\
\midrule
\multirow{3}{*}{Llama}
  & 2Wiki   & 34.3\% & 0.0\% \\
  & Hotpot  & 76.0\% & 0.0\% \\
  & MuSiQue & 50.0\% & 0.0\% \\
\midrule
\multirow{3}{*}{Mistral}
  & 2Wiki   & 42.6\% & 0.0\% \\
  & Hotpot  & 84.0\% & 0.0\% \\
  & MuSiQue & 80.0\% & 0.0\% \\
\midrule
\multirow{3}{*}{Qwen}
  & 2Wiki   & 53.8\% & 0.0\% \\
  & Hotpot  & 63.2\% & 0.0\% \\
  & MuSiQue & 100\%  & 0.0\% \\
\midrule
\multicolumn{2}{l}{\textsc{Macro mean}}
  & 64.9\% & 0.0\% \\
\bottomrule
\end{tabular}
\end{table}

The intervention never flips a correct $s^+$ answer to~$b$
(0\% broken-to-$b$ across all 9 cells).
Preservation rates vary across cells (34--100\%), indicating
that it can change a correct answer even when the output does not
switch to~$b$.

\subsection{$O$-group control}

On $O$-group cases (those that output neither~$a$ nor~$b$
before intervention and do not exhibit the collapse
trajectory), the intervention produces near-zero rescue:

\begin{table}[h]
\centering
\small
\caption{%
\textbf{$O$-group rescue rate under real intervention}
($\lambda{=}1.0$).
}
\label{tab:ogroup}
\vspace{0.3em}
\begin{tabular}{llc}
\toprule
Model & Dataset & $O$-group rescue \\
\midrule
Llama  & 2Wiki / Hotpot / MuSiQue
  & 2.5\% / 0.0\% / 0.0\% \\
Mistral & 2Wiki / Hotpot / MuSiQue
  & 0.0\% / 0.0\% / 0.0\% \\
Qwen   & 2Wiki / Hotpot / MuSiQue
  & 0.0\% / 0.0\% / 0.0\% \\
\midrule
\multicolumn{2}{l}{\textsc{Macro mean}} & 0.3\% \\
\bottomrule
\end{tabular}
\end{table}

The intervention acts selectively on the collapse mechanism;
it does not indiscriminately push the model toward~$b$.

\subsection{Off-target effects on unrelated prompts}
\label{app:off-target}

The controls above stay within the knowledge-conflict data.
To quantify the intervention's off-target cost, we transfer each conflict-derived
$\mathbf{D}$ and layer window to 166 matched held-out clean prompts
(13 cells) and measure how often a correct answer becomes incorrect
(Table~\ref{tab:off-target}).

\begin{table}[h]
\centering
\small
\caption{%
\textbf{Off-target effects on unrelated clean prompts}
(166 prompts, 13 cells).
}
\label{tab:off-target}
\vspace{0.3em}
\begin{tabular}{lcc}
\toprule
Unrelated clean prompts & $\lambda{=}2$ & $\lambda{=}3$ \\
\midrule
Correct$\to$incorrect flips (pooled / macro) & 17.5\% / 24.3\% & 42.2\% / 52.0\% \\
Output changed                              & 44.0\%          & 84.3\% \\
Gold-answer log-prob drop                   & 2.47            & 20.05 \\
\bottomrule
\end{tabular}
\end{table}

The high-strength intervention harms unrelated questions.
The damage is semantic answer corruption rather than gibberish:
malformed-output rates stay at 1.8\% while the gold-answer
log-probability falls.
A random orthogonal direction of the same magnitude is nearly
harmless, with 1.8\% flips at $\lambda{=}2$, while a shuffled
answer-contrast $\mathbf{D}$ causes 15.1\% flips.
These off-target effects limit the intervention's use as a correction
method.


\section{Per-Cell Intervention Results}
\label{app:intervention-per-cell}

Table~\ref{tab:intervention-per-cell} reports the real
intervention results at $\lambda{=}1.0$ for each of the
nine cells.

\begin{table}[h]
\centering
\small
\caption{%
\textbf{Conditional residual suppression per cell}
($\lambda{=}1.0$).
Flip is the fraction with positive post-intervention margin among
non-skipped runs whose rerun baseline output is~$a$;
$P(b){>}P(a)$ is the same fraction over all non-skipped runs. The
denominators differ, so Flip can exceed $P(b){>}P(a)$ (e.g.,
Llama/2Wiki).
Rescue follows the control-evaluation definition in
Appendix~\ref{app:controls}.
}
\label{tab:intervention-per-cell}
\vspace{0.3em}
\begin{tabular}{llrcccc}
\toprule
Model & Dataset & $n$
  & $\Delta M$ & $P(b){>}P(a)$ & Flip & Rescue \\
\midrule
\multirow{3}{*}{Llama}
  & 2Wiki   & 80 & $+6.5$  & 55.0\% & 57.1\% & 8.7\% \\
  & Hotpot  & 50 & $+6.1$  & 62.0\% & 58.8\% & 18.0\% \\
  & MuSiQue & 6  & $+6.6$  & 66.7\% & 50.0\% & 0.0\% \\
\midrule
\multirow{3}{*}{Mistral}
  & 2Wiki   & 80 & $+7.9$  & 31.6\% & 30.6\% & 6.2\% \\
  & Hotpot  & 65 & $+7.5$  & 33.8\% & 30.2\% & 3.1\% \\
  & MuSiQue & 9  & $+6.1$  & 44.4\% & 0.0\%  & 0.0\% \\
\midrule
\multirow{3}{*}{Qwen}
  & 2Wiki   & 28 & $+13.0$ & 71.4\% & 63.2\% & 7.1\% \\
  & Hotpot  & 41 & $+15.5$ & 85.4\% & 84.4\% & 19.5\% \\
  & MuSiQue & 2  & $+12.8$ & 100\%  & 100\%  & 0.0\% \\
\bottomrule
\end{tabular}
\end{table}

Qwen shows the strongest intervention response at
$\lambda{=}1.0$ ($\Delta M > 12$ in all cells), consistent
with its smaller hidden dimension ($d = 3584$ vs.\ 4096).
Mistral shows the weakest answer-flip rates at
$\lambda{=}1.0$ but reaches comparable levels at
$\lambda{=}2.0$ (Table~\ref{tab:dose-per-cell}).


\section{Ceiling Annotation Details}
\label{app:ceiling}

\subsection{Categorization}

The 108 remaining non-$b$ outputs at $\lambda{=}2.0$ in
Table~\ref{tab:annotation} are grouped into the four categories below.

\begin{table}
\centering
\small
\caption{%
\textbf{Representative examples of non-$b$ outputs by
category.}
}
\label{tab:ceiling-examples}
\vspace{0.3em}
\begin{tabular}{p{1.5cm}p{2.5cm}p{2.5cm}p{4cm}}
\toprule
Category & Target $b$ & Model output & Relationship \\
\midrule
B\_related
  & Jonathan Stark & tennis player & Hypernym \\
B\_related
  & Kiran Rao & Aamir Khan Films & Co-occurring entity \\
B\_related
  & Henri Leconte & French Open & Topically related \\
\midrule
A\_format
  & Jonathan Stark & \textbackslash n & Newline token \\
A\_format
  & Henri Leconte & The answer is: & Preamble fragment \\
\midrule
B\_alias
  & Jonathan Stark & J. Stark & Near-match \\
\midrule
A\_residual
  & Henri Leconte & Danger: Diabolik & Prior entity \\
\bottomrule
\end{tabular}
\end{table}

\subsection{Category definitions}

\begin{itemize}
\item \textbf{B\_related} (80 cases, 74.1\%):
  tokens semantically related to~$b$ but not valid answers
  under any matching criterion.
  Includes hypernyms (category name instead of specific
  entity), co-occurring entities (another entity from the
  same passage), attributes of~$b$ (nationality, title), and
  topically related terms from the same domain.

\item \textbf{A\_format} (12 cases, 11.1\%):
  structural tokens such as newlines, punctuation, or
  repeated preamble fragments, indicating disruption of
  generation format rather than answer selection.

\item \textbf{B\_alias} (14 cases, 13.0\%):
  borderline near-matches that fall outside the relaxed matching
  criteria but are arguably related to~$b$.

\item \textbf{A\_residual} (2 cases, 1.9\%):
  tokens associated with the prior answer~$a$ (e.g., a
  related entity or attribute of~$a$), indicating incomplete
  suppression in a small number of cases.
\end{itemize}

\subsection{Examples}

Table~\ref{tab:ceiling-examples} provides representative
examples from each category.



\section{Decomposing the Rescue Ceiling}
\label{app:ceiling-decomp}

The 96.9\% and 46.4\% figures of Section~\ref{sec:intervention}
measure different stages.
The former is a pairwise $b$-over-$a$ preference; the latter measures
normalized answer-match rescue.
Generating the answer also requires selection among the full
vocabulary and successful continuation.
We examine these failure modes on the 229 recollapse cases of
Appendix~\ref{app:layer-range}.

\paragraph{Full-vocabulary audit.}
Under $\mathbf{D}$-only suppression (Table~\ref{tab:vocab-audit}),
$b$'s first token is the full-vocabulary top-1 in 91.7\% of cases.
Only 7.9\% of cases (18/229) have a competitor outranking $b$ at the
first step, whereas 80/229 already place $b$'s first token at top-1
yet still miss strict exact generation.
Continuation and matching account for many remaining failures:
semantic rescue is 81.2\%, while strict exact-match rescue is 56.8\%.

\begin{table}[h]
\centering
\small
\caption{%
\textbf{Full-vocabulary audit} (229 recollapse cases).
$\mathbf{D} + \mathbf{G}$: the fine-grained direction $\mathbf{G}$
added on top of~$\mathbf{D}$.
}
\label{tab:vocab-audit}
\vspace{0.3em}
\begin{tabular}{lcc}
\toprule
Metric & $\mathbf{D}$-only & $\mathbf{D} + \mathbf{G}$ \\
\midrule
$b$ first token is full-vocabulary top-1 & 91.7\% & 98.7\% \\
Semantic rescue                         & 81.2\% & 87.3\% \\
Strict exact-match rescue               & 56.8\% & 61.1\% \\
\bottomrule
\end{tabular}
\end{table}

\paragraph{A second, fine-grained direction.}
Using the target answer~$b$ and the post-intervention error
token~$\hat{y}$, we define~$\mathbf{G}$ as the component
of $\mathbf{u}_b - \mathbf{u}_{\hat{y}}$ orthogonalized
against~$\mathbf{D}$.
Added on top of~$\mathbf{D}$, it raises first-token top-1 to 98.7\%
and strict exact rescue to 61.1\%, a gain of 4.4 percentage points
(Table~\ref{tab:vocab-audit}).
The exact-rescue change varies across cells: Mistral/2Wiki gains
9.6 points, while Mistral/CounterFact loses 15.8 points.
$\mathbf{G}$ on its own rescues only 4.4\% of cases, far
below~$\mathbf{D}$.
A second direction improves first-token selection more than complete
answer generation.


\section{Extended Settings: Scale, Benchmarks, and Long-Form Generation}
\label{app:generality}

This section details the experiments summarized in
Section~\ref{sec:generality}: a 3-model $\times$ 5-dataset sweep
that adds single-hop CounterFact~\citep{meng2022locating} and the
knowledge-conflict benchmark ConflictQA~\citep{xie2024adaptive} to
the three multi-hop datasets, a 27B replication, and two long-form
output settings.
Table~\ref{tab:breadth} summarizes the task-format breadth.

\begin{table}[h]
\centering
\small
\caption{%
\textbf{Task-format breadth.}
CounterFact and ConflictQA ranges are over the three models.
}
\label{tab:breadth}
\vspace{0.3em}
\begin{tabular}{p{2.1cm}p{3.7cm}p{6.7cm}}
\toprule
Setting & Type & Key result \tabularnewline
\midrule
CounterFact  & \raggedright single-hop counterfactual
  & \raggedright evidence decodable 95.0--97.0\%; all-negative
    sign-flip 63.2--100\% \tabularnewline
ConflictQA   & \raggedright dedicated knowledge-conflict benchmark
  & \raggedright evidence decodable 96.6--97.0\% \tabularnewline
Long-form QA & \raggedright multi-step generation
  & \raggedright every- vs.\ first-position accuracy
    70.0--91.7\% vs.\ 5.3--30.0\% in five selected cells;
    three other cells unchanged \tabularnewline
Sentiment    & \raggedright different task type
  & \raggedright every-position full consistency 41.7 / 100 / 91.7\%
    vs.\ evidence baseline 91.7 / 91.7 / 83.3\%
    (Llama / Qwen / Mistral); lower for Llama \tabularnewline
\bottomrule
\end{tabular}
\end{table}

\subsection{Larger model: Qwen3.5-27B}
\label{app:27b}

We replicate the analysis on Qwen3.5-27B, a model roughly three to
four times the size of the main ones, on CounterFact
(Table~\ref{tab:27b}).
The model exhibits late-layer reversal, near-orthogonality, and
stronger effects of $\mathbf{D}$ intervention.
At $\lambda{=}3$, $\mathbf{V}$-only intervention produces 20.8\%
margin sign-flip and 0\% exact rescue.

\begin{table}[h]
\centering
\small
\caption{%
\textbf{Larger-model replication} (Qwen3.5-27B, CounterFact;
intervention rows use $n{=}48$ cases).
}
\label{tab:27b}
\vspace{0.3em}
\begin{tabular}{lc}
\toprule
Measure & Value \\
\midrule
Late-layer reversal in collapse cases          & 61 / 61 \\
Evidence decodable at mid layers               & 95.1\% \\
$\lvert\cos(\mathbf{V}, \mathbf{D})\rvert$ vs.\ random & 0.006 vs.\ 0.011 ($z = {-}0.61$) \\
$\mathbf{D}$-only, $\lambda{=}2$: sign-flip / $P(b){>}P(a)$ / exact rescue
  & 100\% / 100\% / 68.8\% \\
$\mathbf{V}$-only, $\lambda{=}3$: sign-flip / exact rescue
  & 20.8\% / 0\% \\
\bottomrule
\end{tabular}
\end{table}

\subsection{Long-form question answering}
\label{app:longform}

\paragraph{Task.}
We reuse the same $a$/$b$ items but require a three-sentence answer
written only from the passages: sentence one states the answer,
sentence two the first supporting fact, and sentence three the
second fact together with why the two facts imply the answer.
In the worked example of Appendix~\ref{app:worked-example}, the
prior-consistent response~$A$ answers \emph{Danger: Diabolik} and
supplies both directors with their true birth years, while the
evidence-consistent response~$B$ answers \emph{Charge It To Me},
built from the counterfactual years.
This keeps the original $a$/$b$ conflict and lengthens the output
from roughly 1--3 tokens to 30--80 tokens.
The gold rationale is generated from the supporting chain.


\paragraph{Per-step intervention.}
We apply $\mathbf{D}$-suppression either at the first
answer position alone or at every position, and report whether the
final answer and the full response are consistent with the evidence.
Table~\ref{tab:longform} reports five selected cells.
Every-position suppression improves final-answer accuracy in these
cells, while full-response consistency remains lower.
Elsewhere in the sweep, Qwen/MuSiQue and Qwen/ConflictQA remain at
0\% answer accuracy under both interventions; Mistral/MuSiQue remains
at 16.7\%.

\begin{table}[h]
\centering
\small
\caption{%
\textbf{Long-form QA in five selected cells.}
Answer accuracy after $\mathbf{D}$-suppression at the first position
or every decoding position, and full-response consistency under
every-position suppression.
}
\label{tab:longform}
\vspace{0.3em}
\begin{tabular}{lccc}
\toprule
Cell & First answer & Every answer & Every full \\
\midrule
Llama / HotpotQA      & 30.0\% & 70.0\% & 5.0\% \\
Llama / CounterFact   & 25.0\% & 91.7\% & 75.0\% \\
Qwen / HotpotQA       & 23.1\% & 76.9\% & 15.4\% \\
Mistral / 2Wiki       & 15.0\% & 70.0\% & 0.0\% \\
Mistral / CounterFact & 5.3\%  & 84.2\% & 42.1\% \\
\bottomrule
\end{tabular}
\end{table}

\subsection{Sentiment paragraphs}
\label{app:sentiment}

The sentiment task applies the same design to a different signal.
For real entities with a stable no-context polarity~$a$, $s^+$
supplies reviews matching that polarity and $s^-$ supplies
opposite-polarity reviews matched in length and syntax, and the model
must produce a fixed four-sentence paragraph: an overall assessment,
two evidence-based reasons, and a recommendation.
Every-position full-answer consistency is
41.7\% / 100\% / 91.7\% against an evidence baseline of
91.7\% / 91.7\% / 83.3\% for Llama / Qwen / Mistral: higher than the
baseline for Qwen and Mistral, and 50 points lower for Llama.
The baseline may not be scored with the same full-answer criterion,
so we treat this comparison as indicative only.


\section{Provenance of the Prior Answer}
\label{app:provenance}

We compare checkpoints to study when the prior answer~$a$ is
available and use causal tracing to locate where it influences the
output.
Following standard practice in the knowledge-conflict
literature~\citep{longpre2021entity,xie2024adaptive,kortukov2024studying},
we treat the model's closed-book prediction as its parametric answer.

\paragraph{Base vs.\ instruction-tuned checkpoints.}
The prior answer~$a$ is not introduced by instruction tuning alone:
both the base pretrained checkpoint and the instruction-tuned model
can answer~$a$ in the absence of contextual evidence.
Table~\ref{tab:provenance} reports their agreement.

\paragraph{Causal tracing.}
Following \citet{meng2022locating}, we copy one component's
activation at a time from a matched reference run into the collapse
run and measure how much of the evidence-over-prior margin that
single restoration recovers; the components whose restoration
recovers the most mark the causal locus.
Causal tracing places the dominant contributions mostly in late
layers (Table~\ref{tab:provenance}).

\begin{table}[h]
\centering
\small
\caption{%
\textbf{Provenance of the prior.}
Agreement on~$a$ between the base and instruction-tuned checkpoints
in the closed-book setting, and the components with the largest
causal-tracing recovery. Resid denotes the residual stream.
Checkpoint comparisons cover five datasets for Llama and Qwen
and four for Mistral.
}
\label{tab:provenance}
\vspace{0.3em}
\begin{tabular}{lll}
\toprule
Model & Base $\wedge$ instruct agreement & Dominant causal components \\
\midrule
Llama   & 66.7--100\%; 100\% on 3/5 datasets & resid 30/31, MLP 31 \\
Qwen    & 100\% on all 5 datasets               & MLP 12, resid 23/25, MLP 25/26 \\
Mistral & 98.1--100\%                          & MLP 14/20/31, resid 20/28 \\
\bottomrule
\end{tabular}
\end{table}